\documentclass[11pt]{article}
\usepackage[margin=1in]{geometry}
\usepackage[T1]{fontenc}
\usepackage{lmodern}
\usepackage{amsmath}
\usepackage{graphicx}
\usepackage{booktabs}
\usepackage{array}
\usepackage{xcolor}
\usepackage[authoryear,round]{natbib}
\usepackage[hidelinks]{hyperref}
\usepackage{caption}
\usepackage{amssymb}
\usepackage{alltt}
\newsavebox{\codebox}
\usepackage{longtable}
\usepackage[most]{tcolorbox}
\providecommand{\botrule}{\bottomrule}
\providecommand{\tightlist}{\setlength{\itemsep}{0pt}\setlength{\parskip}{0pt}}
\onecolumn
\title{Correcting Split-Sample Skill Scores for a Noisy Baseline}
\author{Jinsong Tan\thanks{The author is employed by Physical Superintelligence PBC; this work was carried out independently, on the author's own time and with personal resources and public data, and is not affiliated with or endorsed by Physical Superintelligence PBC.}\\ Independent researcher\\ \texttt{jinsong.tan@gmail.com}}
\date{November 2026}
\begin{document}
\maketitle
\begin{abstract}Predictions are often scored by their improvement over a baseline, estimated from two independent halves of the test data. When the baseline averages noisy training data, its noise is shared by both halves and stays in the score, so shrinking the baseline can score above zero without data from the new context (such as a new cell line). We correct the score by classical disattenuation, with the baseline's noise share estimated from independent splits of the training data; its algebra is exact, and the moments of its numerator, denominator and noise estimate are proved. With one shared training set and Gaussian context effects, a large enough variance term for the noise-estimate error shared by all contexts provably keeps first-order coverage; our plug-in's adequacy rests on simulation. For leave-one-out evaluation with few contexts we propose a nested interval, from refits omitting pairs of contexts, whose coverage rests on simulation. Decisions should rest on contrasts with pre-specified training-only comparators, under a stated rule needing at least eight contexts (a convention). In simulation with exchangeable contexts and pre-specified comparators, the nested interval covered 0.93 to 0.97 with four to ten contexts. With study-clustered contexts, the simulated leave-one-out mean was biased upwards, as an estimate for contexts from new studies, for contrasts of a panel predictor with cross-validated comparators, so no interval studied is justified for such contexts under leave-one-out. On overlapping four- and eight-line subsets of 43 cell lines from one screen, the nested interval covered an estimated target 0.98 and 0.95 (standard error 0.05 with eight), without assessing the shared-error term. Downsampling the reference with fixed predictions raised the uncorrected score by 0.35 to 0.45 and moved the corrected one by at most 0.008. In functional MRI data about half of the score's item-specific denominator was baseline noise, and no predictor examined scored above the noise-free group mean. In single-cell CRISPR (Perturb-seq) screens, training-only shrinkage scored 0.07 to 0.14 over the measured mean, and the advantage over it of a predictor given a few measured items of the new context depended on benchmark construction.
\end{abstract}

\section*{Use of AI Tools}

This work was carried out with substantial assistance from large language models (Anthropic's Claude Opus 5.5, Claude Fable 5.1 and 5.2, Google's Gemini Argon and OpenAI's GPT 6). Under the author's direction, the models contributed to the derivations, code, analyses, figures and text, and were used to review drafts. The author scoped the problem, chose the methods and made the scientific decisions, and takes full responsibility for the content. The code will be released with a later version.

\section{Introduction}

A common way to score a prediction is by its improvement over a baseline. In forecast verification this is a skill score, one minus the ratio of the prediction's mean squared error to the baseline's \citep{murphy1988mse}. In regression it is the out-of-sample R\ensuremath{\sp{2}}, with a training mean as the baseline \citep{campbell2008predicting, hawinkel2024outofsample}. When the test data are noisy, the errors are estimated from two independent halves of the test data. Inner products between quantities from different halves have no noise term in their expectation, so the target's noise drops out \citep{walther2016reliability, diedrichsen2016crossnobis, pospisil2021unbiased}.

That argument removes only noise that differs between the halves. Often the baseline is itself an average of noisy training data, m = m* + \ensuremath{\varepsilon}, where m* is its \emph{noise-free} version: its expectation over the measurement noise that differs between independent halves of each training context (Section 3.2). The noise \ensuremath{\varepsilon} is the same in both test halves and stays in the baseline's error. A rule that shrinks m towards its mean, fitted on the training data alone, can then beat m on the new context by removing part of m's own noise. Our motivating problem is few-shot transfer in single-cell perturbation screens: a new cell line's responses are predicted from other lines plus a small measured panel (k items of the new context that are measured and given to the predictor) \citep{replogle2022genomescale, nadig2025trade}. The usual baseline, the mean of the training lines, is hard to beat \citep{ahlmanneltze2025linear} and averages only two to four noisy lines.

The size of the problem is easiest to see with predictors that cannot have learned anything about the new context. On four CRISPRi Perturb-seq lines (pooled CRISPR-interference screens with single-cell RNA readout; Section 8), four shrinkages of m that use only the training data scored 0.07 to 0.14 over the measured m on the item-specific part of the response (how items differ from each other once each feature's mean shift is removed; Section 3.4). With functional MRI responses to natural images, where the baseline is the mean of other subjects' single-trial responses, about half of the item-specific yardstick (the squared deviation of the new context from the baseline, the denominator of the score) was reference noise; with four subjects every predictor we tried, apart from the measured mean itself, scored 0.25 to 0.37 over the measured group mean, but none scored above the noise-free group mean, with four subjects or eight (Section 9).

Two quantities answer different questions. \emph{The gain over specified training-only procedures}, which do not use the new context's measurements, is a contrast with those rules; it is the quantity on which decisions should rest. Interpreting it as the incremental value of the new-context measurements requires a matched comparator, such as the same predictor without its panel, or further assumptions. \emph{The absolute level} needs a zero point: skill over the measured m has a zero that training-only shrinkage can pass, whereas skill over the noise-free m*, R*, has m* itself as its zero.

\emph{Contributions.} The correction of the level is not new in kind. R* = 1 \ensuremath{-} (1 \ensuremath{-} R)/(1 \ensuremath{-} q), with q the share of the yardstick that is reference noise, is method-of-moments disattenuation \citep{spearman1904proof, fuller1987measurement, carroll2006measurement}, applied to the reference inside a ratio of errors, with the noise energy estimated from independent splits (giving the estimate \ensuremath{\hat{q}}). Our contributions are around it.

\begin{enumerate}
\item
  \emph{A diagnosis and its exact algebra.} The split-sample score targets skill over the noisy baseline; its gap to skill over the noise-free baseline is q(1 \ensuremath{-} R*) exactly (Propositions 2--3).
\item
  \emph{The shared-reference covariance.} Every context scored against the same training data shares the error of \ensuremath{\hat{q}}. We give its covariance exactly, including under leave-one-context-out (Proposition 4), a plug-in estimate \ensuremath{\hat{V}}\ensuremath{\sb{q}} and a rule for when it matters (Section 6.2). Adding a q-term (an extra variance term for the error of \ensuremath{\hat{q}} that all contexts share) at least as large as the common-error variance does not lower first-order coverage, with one shared training set and under Gaussian context effects; none is needed when the common error is negligible (Proposition 7). That the plug-in meets the first requirement is proved only in a stated regime, and the result does not cover the leave-one-context-out intervals of the applications. In the fMRI data with four subjects the q-term carried 24 to 31\% of the interval variance for the baseline and at most 15\% for contrasts; at genome scale it is negligible.
\item
  \emph{A nested interval for leave-one-context-out with few contexts.} Folds share training data, so the usual interval is too narrow, most of all for contrasts. For a pre-specified fold statistic with finite variance we show that the dependence between folds starts at the pairwise interaction between a held-out and a training context. We propose an interval that estimates it from refits that leave out pairs of contexts, and we derive the bias of that estimate for its pairwise terms; the bias can have either sign (Section 6.3). The interval's coverage is assessed by simulation. With exchangeable contexts its gain over the Nadeau--Bengio correction (\ensuremath{\surd}(1 + C/L) times the usual half-width, with no refits) is width, not coverage (1.19 against 1.45 times the usual width with ten contexts); with clustered contexts it is wider. On subsets of real cell lines with a small pair term it covered a plug-in version of its target (Section 8.6).
\item
  \emph{A reporting principle.} Report the contrast with pre-specified training-only comparators as the decision quantity, on a stated scale with a ratio-free, q-free check (the energy contrast: the difference of the two predictions' estimated error reductions before division by the yardstick), under a stated decision rule, with R* and \ensuremath{\hat{q}} for the level and how m* was constructed (Sections 6.4 and 10).
\end{enumerate}

Within one context R* is an increasing affine function of R, so the correction never reorders predictors there. Every interval in this paper targets contexts like those analysed (Section 3.5). The method needs both test halves of every scored item, so it evaluates predictions in a benchmark; it does not apply where only a panel of the new context is measured.

\emph{Roadmap.} Section 3 defines the two scores and the targets of inference, and Section 4 the estimators; Box 2, at the end of Section 4, lists the steps of an analysis. Section 5 states the properties of the estimators. Section 6 gives the intervals: the context t-interval with the q-term when all contexts share one training set (Section 6.2), the nested interval for leave-one-context-out (Section 6.3), and the decision scale and decision rule (Section 6.4). Sections 6.4 and 10 state what to report. Sections 5, 6.1--6.3 and 6.5 give the conditions and proofs behind them; Section 7 tests the intervals in simulation, and Sections 8 and 9 apply them to perturbation screens and to functional MRI.

\begin{figure}[!htbp]
\centering
\includegraphics[width=0.8\textwidth,height=0.55\textheight,keepaspectratio]{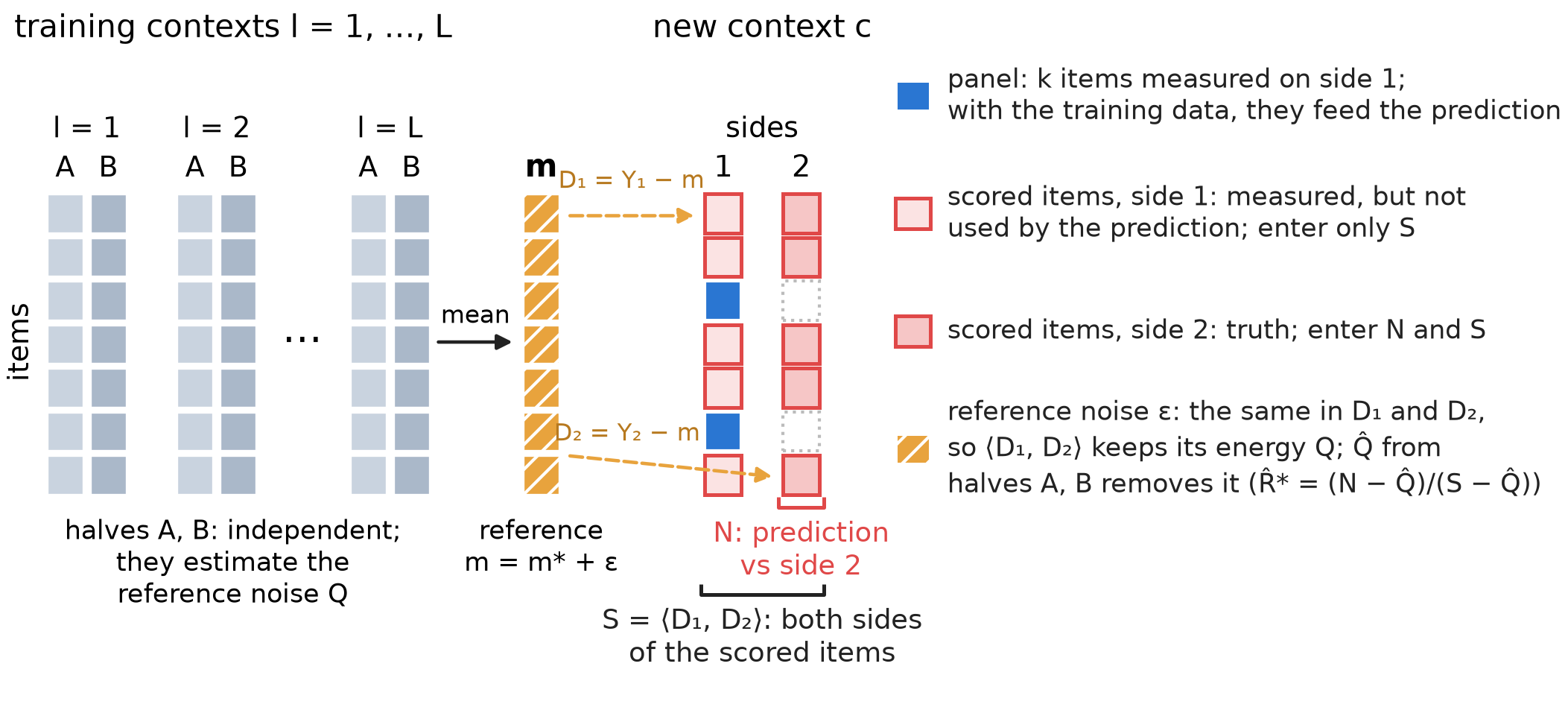}
\setcounter{figure}{0}
\caption{The setting. Each of L training contexts is measured in two independent training halves, A and B; the reference m averages the training responses. The new context is measured in two test halves (sides 1 and 2) with disjoint cells. Side 1 supplies the panel of k measured items (blue). Every scored item is measured on both sides: side 2 is its truth, and enters both N and the yardstick S; side 1 enters only S = \ensuremath{\langle}D\ensuremath{\sb{1}}, D\ensuremath{\sb{2}}\ensuremath{\rangle} (brackets). The reference noise \ensuremath{\varepsilon} is the same in the deviations D\ensuremath{\sb{1}} = Y\ensuremath{\sb{1}} \ensuremath{-} m and D\ensuremath{\sb{2}} = Y\ensuremath{\sb{2}} \ensuremath{-} m of both sides (dashed arrows), so S keeps its energy Q; the estimate \ensuremath{\hat{Q}} from the training halves removes it. \newline\emph{Alt text:} Schematic with paired columns for the training contexts' halves A and B, an arrow to a hatched reference column m, and two columns for the new context's sides 1 and 2, with panel items blue on side 1 and scored items red on both. A bracket under side 2 is labelled N, one under both sides S. Dashed arrows run from m to both sides.\label{fig:1}}
\end{figure}

\section{Related Work}

\emph{Skill scores and the choice of reference.} R is the mean-squared-error skill score of \citet{murphy1988mse}. \citet{murphy1992climatology} argued that the reference should be the most accurate naive forecast available, and \citet{mason2004climatology} that climatology is a harsh one; both treat the reference as known, and \citet{bradley2008sampling} give the sampling uncertainty of the Brier skill score. \citet{hamill2006measuring} showed that pooling skill over samples with different climatologies can report skill that is not there, a caution for averaging R over contexts with different q. Our training-only comparators are the analogue of Murphy's best naive reference. Choosing the comparator as the best of several on the same data is a data-snooping problem \citep{white2000reality, hansen2005spa} and changes the target of inference \citep{berk2013valid, leeb2005model}; our theory is for comparators fixed in advance, and contrasts with a comparator chosen on the same folds are reported only as descriptive (Section 6.3).

\emph{Measurement error and disattenuation.} Subtracting a replicate-based estimate of the noise energy is the method-of-moments correction of measurement-error models \citep{spearman1904proof, fuller1987measurement, carroll2006measurement, buonaccorsi2010measurement, searle1992variance}. The closest precedent inside a skill score is the debiased ranked probability skill score \citep{muller2005rpssd, weigel2007discrete}, which adds a known term for the finite forecast ensemble to the reference score. Here the noise is in the reference, shared by the evaluation halves and by every context. Fair scores and observation error in scores \citep{ferro2014fair, ferro2017obserror} correct the forecast or the target, and \citet{clark2007nested} adjust for noise in the competitor. The out-of-sample R\ensuremath{\sp{2}} against a historical mean \citep{campbell2008predicting, hawinkel2024outofsample} credits the predictor with the benchmark's estimation error, so it corresponds to our R (skill over the measured baseline), not to R* (skill over the noise-free baseline).

\emph{Noise ceilings and cross-validated estimators.} Target-side corrections are well developed \citep{sahani2003linear, hsu2004quantifying, david2005predicting, schoppe2016measuring, kay2013compressive, lagecastellanos2019noiseceiling, pospisil2021unbiased}. Our energy estimator is the cross-validated inner product of \citet{walther2016reliability} and \citet{diedrichsen2016crossnobis}. Leave-one-out group means serve as noise ceilings in representational similarity \citep{nili2014toolbox} and intersubject-correlation analyses \citep{nastase2019measuring}, without removing their own noise from the score. Perturbation benchmarks calibrate scores between a mean baseline and a split-half duplicate ceiling \citep{vollenweider2026signal} or by a reliability ceiling \citep{wang2026reliable}; neither has a noise term for the mean baseline, nor, to our knowledge, do other benchmarks and reviews of the field \citep{vinastorne2025systema, mejia2025diversity, kernfeld2025comparison, ji2021machine}.

\emph{Inference for cross-validated skill.} Our estimand is conditional on the training data. In forecast comparison, tests of equal accuracy rest on the mean loss differential \citep{diebold1995comparing}; \citet{west1996asymptotic} showed that the estimation error of fitted models enters the variance of out-of-sample comparisons, the precedent for our q-term, where the estimated quantity is a reference shared by every context; and \citet{giacomini2006tests} made the forecasting method with its estimated parameters, rather than a population model, the object of inference, as our conditional target does. In cross-validation the average of the folds' conditional errors is the natural target, and its first-order variance is that of the held-out units' own losses \citep{bayle2020crossvalidation, austern2025asymptotics, bates2024crossvalidation}. Folds share training data, so the naive interval is too narrow \citep{dietterich1998approximate, nadeau2003inference, bouckaert2004evaluating}, and no estimator of the variance of the procedure-level error is unbiased from one run \citep{bengio2004unbiased}; U-statistic estimators use the overlap between training sets to estimate it \citep{markatou2005analysis, wang2014variance}. Nested cross-validation \citep{bates2024crossvalidation} refits on nested subsets, as we do, but with many units and repeated splits. Few-group remedies \citep{ibragimov2010tstatistic, cameron2008bootstrap, bell2002bias} assume independent group-level errors, which leave-one-context-out folds are not. Grouped (for example leave-one-study-out) cross-validation is the standard design for structured data \citep{roberts2017crossvalidation}. The decomposition tools are classical \citep{hoeffding1948class, efron1981jackknife, shao1989general}; the estimate of our pair term is a reciprocity covariance of an off-diagonal two-way layout, as in round-robin \citep{warner1979round} and diallel \citep{griffing1956concept} designs.

\section{Setup and Estimands}

\subsection{Objects}

Items (perturbations, images) t, n of them, are scored on features (genes, brain parcels) g = 1, \ldots, G. All arrays are n \ensuremath{\times} G and are multiplied entrywise by a mask K that removes entries not to be scored. \ensuremath{\langle}X, Y\ensuremath{\rangle} is the sum of entrywise products. \ensuremath{\|}X\ensuremath{\|}\ensuremath{\sp{2}} = \ensuremath{\langle}X, X\ensuremath{\rangle} is called an \emph{energy} (a sum of squares). There are L training contexts, each measured in two independent \emph{training halves} A and B. The \emph{reference} m averages both halves (\emph{two-split} reference, m = (m\ensuremath{\sp{A}} + m\ensuremath{\sp{B}})/2) or half A only (\emph{one-split}, m = m\ensuremath{\sp{A}}). A new context c is measured in two \emph{test halves} (sides) h = 1, 2 with disjoint cells (or trials). Side 1 feeds the prediction and supplies the panel of k measured items; the other items are scored, and side 2 is used for them as truth. A \emph{panel} is one random draw of the k panel items; each context is scored over J such draws (panels j = 1, \ldots, J). Table 1 lists the notation used in the main text; Supplementary Table S1 lists every symbol.

\begingroup\small\setlength{\tabcolsep}{3.0pt}
\renewcommand{\arraystretch}{1.0}
\setlength{\LTpre}{8pt}\setlength{\LTpost}{6pt}
\begin{longtable}{@{}>{\raggedright\arraybackslash}p{83.0pt}>{\raggedright\arraybackslash}p{345.0pt}@{}}
\multicolumn{2}{@{}p{434.0pt}@{}}{\small\textbf{Table~1.}~Notation.\strut} \\[3pt]
\toprule
Symbol & Meaning \\
\midrule
\endfirsthead
\toprule
Symbol & Meaning \\
\midrule
\endhead
c = 1, \ldots, C; l = 1, \ldots, L; j = 1, \ldots, J & new (held-out) contexts; training contexts; panels \\
m, m*, \ensuremath{\varepsilon} & reference, noise-free reference, reference noise \ensuremath{\varepsilon} = m \ensuremath{-} m* \\
\ensuremath{\mu}\ensuremath{\sb{c}}; \ensuremath{\hat{y}}; d & expected response of context c (both sides); prediction; d = K(\ensuremath{\hat{y}} \ensuremath{-} m) \\
D, D*; D\ensuremath{\sb{1}}, D\ensuremath{\sb{2}} & K(\ensuremath{\mu}\ensuremath{\sb{c}} \ensuremath{-} m), K(\ensuremath{\mu}\ensuremath{\sb{c}} \ensuremath{-} m*); deviations measured on sides 1 and 2 \\
W & error energy \ensuremath{\|}K(\ensuremath{\hat{y}} \ensuremath{-} \ensuremath{\mu}\ensuremath{\sb{c}})\ensuremath{\|}\ensuremath{\sp{2}} \\
R, R*; \ensuremath{\bar{R}}, R\ensuremath{\sp{\circ}}; \ensuremath{\bar{R}}*, R\ensuremath{\sp{\circ}}* & skill against m and against m*; their shift and item-specific parts \\
N, S, \ensuremath{\hat{Q}} & estimates of \ensuremath{\|}D\ensuremath{\|}\ensuremath{\sp{2}} \ensuremath{-} W, of \ensuremath{\|}D\ensuremath{\|}\ensuremath{\sp{2}} (the \emph{yardstick}), and of the reference-noise energy \\
Q, Q\ensuremath{\sb{\mathrm{eff}}}; q, q\ensuremath{\sb{\mathrm{eff}}} & reference-noise energy, expected and realised; their shares of \ensuremath{\|}D\ensuremath{\|}\ensuremath{\sp{2}} \\
A\ensuremath{\sb{c}}, B\ensuremath{\sb{c}} & panel sums of N \ensuremath{-} \ensuremath{\hat{Q}} and S \ensuremath{-} \ensuremath{\hat{Q}} in context c (the numerator and denominator of \ensuremath{\hat{R}}*\ensuremath{\sb{c}}) \\
V\ensuremath{\sb{q}}, \ensuremath{\hat{V}}\ensuremath{\sb{q}}; \ensuremath{\hat{\gamma}}; g\ensuremath{\sb{F}} & covariance of the \ensuremath{\hat{Q}} errors of two contexts, its plug-in (Section 5); pair-interaction estimate (6.3); Fieller statistic (6.4) \\
\botrule
\end{longtable}
\endgroup

\emph{Conditioning.} \ensuremath{\mathcal{S}}\ensuremath{\sb{c}} denotes everything the two sides of context c share (its run, guides, plates; for fMRI, the subject and session structure), and \ensuremath{\mathcal{F}}\ensuremath{\sb{1}} the training data, \ensuremath{\mathcal{S}}\ensuremath{\sb{c}} and side 1 on all items, given which every prediction built from side 1 and the training data is fixed for a given panel draw (details: Supplementary Section S9.1).

\subsection{The Estimand}

The side means are \ensuremath{\mu}\ensuremath{\sb{hc}} = E{[}Y\ensuremath{\sb{h}} \textbar{} \ensuremath{\mathcal{S}}\ensuremath{\sb{c}}{]}, and condition (A3) of Table 3 says \ensuremath{\mu}\ensuremath{\sb{1c}} = \ensuremath{\mu}\ensuremath{\sb{2c}} =: \ensuremath{\mu}\ensuremath{\sb{c}}. We assume (A0): the training data are independent of the cells of context c, given \ensuremath{\mathcal{S}}\ensuremath{\sb{c}} and the noise-free training responses. Then \ensuremath{\varepsilon} is independent of (\ensuremath{\mu}\ensuremath{\sb{c}}, e\ensuremath{\sb{1}}, e\ensuremath{\sb{2}}), where e\ensuremath{\sb{h}} = K(Y\ensuremath{\sb{h}} \ensuremath{-} \ensuremath{\mu}\ensuremath{\sb{hc}}) is the side noise.

\textbf{Definition (estimand).} The skill of the prediction actually made over the noise-free reference is

\[R^{*}_c=1-\frac{W}{\|D^{*}\|^2},\qquad W=\|K(\hat y-\mu_c)\|^2 .\]

It is conditional on \ensuremath{\mathcal{F}}\ensuremath{\sb{1}}: \ensuremath{\|}D*\ensuremath{\|}\ensuremath{\sp{2}} does not involve the reference noise, and the training data enter only through \ensuremath{\hat{y}}. The \emph{skill over the measured reference} is R\ensuremath{\sb{c}} = 1 \ensuremath{-} W/\ensuremath{\|}D\ensuremath{\|}\ensuremath{\sp{2}}. Both are 1 for a perfect prediction; R\ensuremath{\sb{c}} is 0 for \ensuremath{\hat{y}} = m and R*\ensuremath{\sb{c}} is 0 for \ensuremath{\hat{y}} = m*. For a training-only comparator \ensuremath{\hat{y}}\ensuremath{\sb{0}}, the \emph{decision contrast} is R*(\ensuremath{\hat{y}}) \ensuremath{-} R*(\ensuremath{\hat{y}}\ensuremath{\sb{0}}); on the R scale it is (1 \ensuremath{-} q\ensuremath{\sb{\mathrm{eff}}}) times as large, R(\ensuremath{\hat{y}}) \ensuremath{-} R(\ensuremath{\hat{y}}\ensuremath{\sb{0}}) = (1 \ensuremath{-} q\ensuremath{\sb{\mathrm{eff}}}){[}R*(\ensuremath{\hat{y}}) \ensuremath{-} R*(\ensuremath{\hat{y}}\ensuremath{\sb{0}}){]}, so its sign in a context needs no estimate of q.

\emph{What ``noise-free'' means.} In this paper \textbf{noise-free} always means free of the noise that differs between the halves of a training context: m* = E{[}m \textbar{} \ensuremath{\mathcal{S}} of the training contexts, their truths{]}. With random cell halves of pooled single-cell screens, this is cell-sampling noise; guide efficiency, library, lanes, ambient RNA and culture batch are shared by the halves and belong to m*. For fMRI with repeats randomised to halves, m* is the infinite-repeat group mean of these subjects and sessions. The estimand is therefore \emph{experiment-level}.

\emph{Which question each estimand answers.} R asks whether \ensuremath{\hat{y}} beats the baseline a user actually has; R*, how it stands against a zero point that does not move with the reference noise. R* \textgreater{} 0 does not by itself show learning from the new context: shrinkage tuned by cross-validation can approach m* (Section 8.3).

\subsection{Interpreting the Gap}

By Proposition 3(a), for every prediction,

\[R = q_{\rm eff} + (1-q_{\rm eff})\,R^{*},\]

where q\ensuremath{\sb{\mathrm{eff}}} is the score that m* itself receives against m, and R* is the skill beyond it. Here q\ensuremath{\sb{\mathrm{eff}}} is the noise share realised with the training data at hand and q the share of the expected noise energy Q (Table 1); the identity holds exactly with q\ensuremath{\sb{\mathrm{eff}}} (Proposition 3), whereas \ensuremath{\hat{Q}} estimates Q and, given the training data, does not track Q\ensuremath{\sb{\mathrm{eff}}} (Proposition 3(d)). The gap R \ensuremath{-} R* = q\ensuremath{\sb{\mathrm{eff}}}(1 \ensuremath{-} R*) is a change of yardstick, \ensuremath{\|}D\ensuremath{\|}\ensuremath{\sp{2}} \ensuremath{\rightarrow} \ensuremath{\|}D*\ensuremath{\|}\ensuremath{\sp{2}}. The gap is not the amount of noise a prediction removed. For example, m removes no noise yet has gap q/(1 \ensuremath{-} q), and m* removes all of it yet has gap q. A predictor with R \ensuremath{\leq} q\ensuremath{\sb{\mathrm{eff}}} is no better than m*. How much of R comes from removing m's noise is not identified without a counterpart rule on noise-free training data (Supplementary Section S2.9).

\begin{tcolorbox}[breakable,enhanced jigsaw,colback=white,colframe=black!45,boxrule=0.5pt,arc=0pt,left=5pt,right=5pt,top=4pt,bottom=4pt,fontupper=\small]
\setlength{\parindent}{0pt}\setlength{\parskip}{3pt}
\textbf{Box 1. A one-feature version.} Take one feature and n items, all centred over items. The new context is \ensuremath{\mu}\ensuremath{\sb{t}} = a\ensuremath{\cdot}m*\ensuremath{\sb{t}} + \ensuremath{\delta}\ensuremath{\sb{t}}: it scales the noise-free reference by a and adds an item part \ensuremath{\delta}\ensuremath{\sb{t}}, independent of m*, with variance \ensuremath{\sigma}\ensuremath{\sb{\ensuremath{\delta}}}\ensuremath{\sp{2}}. The measured reference is m\ensuremath{\sb{t}} = m*\ensuremath{\sb{t}} + \ensuremath{\varepsilon}\ensuremath{\sb{t}} with noise variance \ensuremath{\sigma}\ensuremath{\sb{\ensuremath{\varepsilon}}}\ensuremath{\sp{2}}, and m*\ensuremath{\sb{t}} has spread s\ensuremath{\sp{2}}. Per item, the noise-free yardstick is E* = (a \ensuremath{-} 1)\ensuremath{\sp{2}}s\ensuremath{\sp{2}} + \ensuremath{\sigma}\ensuremath{\sb{\ensuremath{\delta}}}\ensuremath{\sp{2}}, the measured one is E* + \ensuremath{\sigma}\ensuremath{\sb{\ensuremath{\varepsilon}}}\ensuremath{\sp{2}}, and q = \ensuremath{\sigma}\ensuremath{\sb{\ensuremath{\varepsilon}}}\ensuremath{\sp{2}}/(E* + \ensuremath{\sigma}\ensuremath{\sb{\ensuremath{\varepsilon}}}\ensuremath{\sp{2}}). A rescaled reference \ensuremath{\lambda}\ensuremath{\cdot}m has error (a \ensuremath{-} \ensuremath{\lambda})\ensuremath{\sp{2}}s\ensuremath{\sp{2}} + \ensuremath{\sigma}\ensuremath{\sb{\ensuremath{\delta}}}\ensuremath{\sp{2}} + \ensuremath{\lambda}\ensuremath{\sp{2}}\ensuremath{\sigma}\ensuremath{\sb{\ensuremath{\varepsilon}}}\ensuremath{\sp{2}}.

\emph{Nothing to learn} (a = 1). The best \ensuremath{\lambda} is the reliability \ensuremath{\kappa} = s\ensuremath{\sp{2}}/(s\ensuremath{\sp{2}} + \ensuremath{\sigma}\ensuremath{\sb{\ensuremath{\varepsilon}}}\ensuremath{\sp{2}}), and \ensuremath{\lambda}\ensuremath{\cdot}m scores R = q(1 \ensuremath{-} \ensuremath{\kappa}) \textgreater{} 0 against m but R* = \ensuremath{-}\ensuremath{\kappa}q/(1 \ensuremath{-} q) \textless{} 0 against m*. Shrinking a noisy mean beats the mean, but not the noise-free mean. With s\ensuremath{\sp{2}} = 1, \ensuremath{\sigma}\ensuremath{\sb{\ensuremath{\delta}}}\ensuremath{\sp{2}} = 0.6 and \ensuremath{\sigma}\ensuremath{\sb{\ensuremath{\varepsilon}}}\ensuremath{\sp{2}} = 0.08: q = 0.118; m has R* = \ensuremath{-}0.133; the best \ensuremath{\lambda} = 0.926 gives R = 0.009, R* = \ensuremath{-}0.123.

\emph{An amplitude to learn} (a = 1.3, \ensuremath{\sigma}\ensuremath{\sb{\ensuremath{\varepsilon}}}\ensuremath{\sp{2}} = 0.09). The best factor \ensuremath{\lambda} = 1.193 \textgreater{} 1 \emph{expands} m: R = 0.052, R* = \ensuremath{-}0.072.

\emph{Two error scales.} \ensuremath{\hat{q}} has two errors: one that differs between contexts, which is seen by the spread of the per-context scores across contexts, and one common to all contexts scored against the same training data; only the second needs the q-term (Supplementary Section S1.2). For the two-split cross-split estimate of q with independent entries, the error \emph{per context} has SD 2\ensuremath{\surd}(q/n) (from Proposition 4(b): Var(\ensuremath{\hat{q}} \ensuremath{-} q\ensuremath{\sb{\mathrm{eff}}}) = 4q/n; 0.02 with n = 1,000, q = 0.12). The error \emph{common to all contexts} scored against the same training data has relative SD 2/\ensuremath{\surd}n when \ensuremath{\Delta} = 0 (here a = 1), which does not involve q (Section 6.2; 0.06\% of Q with n = 10\ensuremath{\sp{7}}, 6\% with n = 1,000); in general it is (2/\ensuremath{\surd}n)\ensuremath{\cdot}{[}1 + (a \ensuremath{-} 1)\ensuremath{\sp{2}}s\ensuremath{\sp{2}}/\ensuremath{\sigma}\ensuremath{\sb{\ensuremath{\varepsilon}}}\ensuremath{\sp{2}}{]}\ensuremath{\sp{1/2}}, the second factor being the \ensuremath{\Delta} part of Proposition 4(c) (\ensuremath{\surd}2 in the second case above, where (a \ensuremath{-} 1)\ensuremath{\sp{2}}s\ensuremath{\sp{2}} = \ensuremath{\sigma}\ensuremath{\sb{\ensuremath{\varepsilon}}}\ensuremath{\sp{2}} = 0.09).

\end{tcolorbox}

\subsection{Shift and Item-Specific Parts}

Let \ensuremath{\Pi}\ensuremath{\sp{\circ}} subtract, for each feature, its mean over the unmasked items, and \ensuremath{\bar{\Pi}} = I \ensuremath{-} \ensuremath{\Pi}\ensuremath{\sp{\circ}}. The \emph{shift} \ensuremath{\bar{\Pi}}D holds each feature's mean deviation in every row; the \emph{item-specific part} \ensuremath{\Pi}\ensuremath{\sp{\circ}}D says how the items differ from each other. \ensuremath{\bar{R}} and R\ensuremath{\sp{\circ}} are the scores computed after applying \ensuremath{\bar{\Pi}} or \ensuremath{\Pi}\ensuremath{\sp{\circ}} to every array, and \ensuremath{\bar{R}}*, R\ensuremath{\sp{\circ}}* likewise against m*. The split is an orthogonal (two-way analysis-of-variance) decomposition, used here as a reporting device. In perturbation data the shift is large and easy, and the reference noise is almost all item-specific, so we focus on R\ensuremath{\sp{\circ}} and R\ensuremath{\sp{\circ}}*. In the fMRI data each voxel is z-scored within its session, so the shift is near zero and its scores are not interpretable (Section 9).

\subsection{Aggregation, Targets and the Population of Contexts}

Context c is scored with J panels. Within a context we sum numerators and denominators over panels and take their ratio, \ensuremath{\hat{R}}*\ensuremath{\sb{c}} = A\ensuremath{\sb{c}}/B\ensuremath{\sb{c}}; over contexts we take the equal-weight mean. So within a context panels are weighted by their yardstick (a ratio of sums), and across contexts each context counts once (a mean of ratios); the ratio of the across-context means, \ensuremath{\bar{A}}/\ensuremath{\bar{B}}, estimates a different target, the ratio of means \ensuremath{\theta}\ensuremath{\sb{\mathrm{ROM}}} (Section 6.4). Because q\ensuremath{\sb{c}} differs between contexts, the mean of R*\ensuremath{\sb{c}} is not an affine function of the mean of R\ensuremath{\sb{c}}, so both are computed per context.

\emph{Why target II and \ensuremath{\theta}\ensuremath{\sb{\mathrm{LOO}}}.} An evaluation asks how well rules fitted on the available training contexts do on new ones: a conditional target, as in cross-validation \citep{bates2024crossvalidation, bayle2020crossvalidation}. Under leave-one-context-out each context has its own training set, and \ensuremath{\theta}\ensuremath{\sb{\mathrm{LOO}}} = C\ensuremath{\sp{-1}} \ensuremath{\Sigma}\ensuremath{\sb{c}} E{[}R*\ensuremath{\sb{\mathrm{new}}} \textbar{} T\ensuremath{\sb{c}}{]} averages the fold-specific conditional skills, R*\ensuremath{\sb{\mathrm{new}}} being the skill on a new context of the rules fitted in fold c.~It equals target II when all contexts share one training set, and differs from the procedure-level U, which also averages over training sets \citep{bengio2004unbiased}. These targets are defined for comparators fixed before the folds are scored. In words: \emph{target II}, E\ensuremath{\sb{c}}{[}R*\ensuremath{\sb{c}} \textbar{} T{]}, is the mean skill, over new contexts like these, of the rules fitted on the one training set T that all contexts share; \emph{\ensuremath{\theta}\ensuremath{\sb{\mathrm{LOO}}}} is the same quantity averaged over the C fold-specific training sets of leave-one-context-out; and \emph{U} also averages over fresh training sets. Section 8.6 uses \ensuremath{\theta}\ensuremath{\sb{\mathrm{LOO}}}(S), which is \ensuremath{\theta}\ensuremath{\sb{\mathrm{LOO}}} for one subset S of the cell lines. Table 2 lists the estimands that this design can target and what each interval covers.

\begingroup\small\setlength{\tabcolsep}{3.0pt}
\renewcommand{\arraystretch}{1.0}
\setlength{\LTpre}{8pt}\setlength{\LTpost}{6pt}
\begin{longtable}{@{}>{\raggedright\arraybackslash}p{64.0pt}>{\raggedright\arraybackslash}p{51.7pt}>{\raggedright\arraybackslash}p{39.5pt}>{\raggedright\arraybackslash}p{162.2pt}>{\raggedright\arraybackslash}p{92.6pt}@{}}
\multicolumn{5}{@{}p{434.0pt}@{}}{\small\textbf{Table~2.}~Estimands, their intervals, and the coverage this paper shows for each. T: the training data (one draw). ``Averaged over T'': the q-term aims at coverage over repeated draws of the training noise with the noise-free training responses fixed; the main simulations redraw those responses as well, and Section 7.4 also holds them fixed. Proved: what holds exactly or to first order (Sections 5--6); everything else rests on simulation (Section 7). n/a: none.\strut} \\[3pt]
\toprule
Estimand & Estimator & Interval & Coverage shown & Proved \\
\midrule
\endfirsthead
\toprule
Estimand & Estimator & Interval & Coverage shown & Proved \\
\midrule
\endhead
Target II, E\ensuremath{\sb{c}}{[}R*\ensuremath{\sb{c}} \textbar{} T{]} (shared training) & mean of per-context ratios & context t + q-term (6.2) & averaged over T: 0.935--0.977 (Table 4); truths fixed: 0.926--0.976, single truth sets 0.88--0.99 (Supplementary Table S15); given T: 0.66--1.00 (Table 4(c)) & moments (Props 2--4); first-order coverage under Gaussian context effects if the q-term is adequate (Prop 7) \\
\ensuremath{\theta}\ensuremath{\sb{\mathrm{LOO}}}, single predictor & mean of per-fold ratios & context t + q-term & averaged over T: 0.90--0.97 at C = 4 (Table S20) & moments as above; Prop 7 does not apply (folds dependent) \\
\ensuremath{\theta}\ensuremath{\sb{\mathrm{LOO}}}, contrast with a pre-specified comparator & mean of per-fold contrasts & nested interval (6.3) & exchangeable: 0.93--0.97; \ensuremath{\lambda}\ensuremath{\cdot}m \ensuremath{-} selected (outside (F)): 0.88--0.89 (Table 5); clustered, observed studies, PACT-like contrasts: 0.92--1.00 (target not fold-matched); new studies: not justified, 0.00--1.00 (Table 6); plug-in target \ensuremath{\theta}\ensuremath{\sb{\mathrm{LOO}}}(S) on real subsets, small pair term, q-term not assessed: 0.98 (C = 4), 0.95 (C = 8) (Section 8.6) & decomposition (Prop 5(a)); exact pivot under additivity (Prop 6(a)); bias of the pair term (6.3); coverage: simulation only \\
Energy contrast E\ensuremath{\sb{c}}{[}\ensuremath{\|}D*\ensuremath{\sb{c}}\ensuremath{\|}\ensuremath{\sp{2}} \ensuremath{-} W\ensuremath{\sb{c}}(\ensuremath{\hat{y}}){]} \ensuremath{-} E\ensuremath{\sb{c}}{[}\ensuremath{\|}D*\ensuremath{\sb{c}}\ensuremath{\|}\ensuremath{\sp{2}} \ensuremath{-} W\ensuremath{\sb{c}}(\ensuremath{\hat{y}}\ensuremath{\sb{0}}){]} & \ensuremath{\bar{A}} (6.4) & t or nested & used as a check (Section 6.4) & \ensuremath{\bar{A}} unbiased averaged over T; finite moments, so Props 5--6 apply to it directly; no q \\
Ratio of means (weights by yardstick) & \ensuremath{\bar{A}}/\ensuremath{\bar{B}} & Fieller set with v (6.4) & averaged over T: 0.92--0.96 (Table S18) & Fieller approximation; not consistent from one T \\
\botrule
\end{longtable}
\endgroup

\emph{The population of contexts.} (B4) and (B5) treat the contexts as exchangeable. With contexts from a few studies the leave-one-out mean is biased downwards in simulation for a new context \emph{from an observed study} (by 0.01 to 0.26 for the contrasts of Table 6) and upwards for one \emph{from a new study} (0.19 to 0.59 for contrasts of a panel predictor with a CV-based comparator; Table 6, Supplementary Table S37), because every held-out context has a same-study partner in its training set (Section 7.6); no variance term repairs a bias. Our inferential target is therefore \emph{contexts like those in the observed studies} (Sections 8--9).

\section{Estimators}

\emph{Split-sample skill.} With D\ensuremath{\sb{h}} = K(Y\ensuremath{\sb{h}} \ensuremath{-} m) the deviation measured on side h, per panel,

\[N=2\langle d,D_2\rangle-\|d\|^2,\qquad S=\langle D_1,D_2\rangle,\qquad \hat R=N/S .\]

N rests on 2\ensuremath{\langle}d, D\ensuremath{\rangle} \ensuremath{-} \ensuremath{\|}d\ensuremath{\|}\ensuremath{\sp{2}} = \ensuremath{\|}D\ensuremath{\|}\ensuremath{\sp{2}} \ensuremath{-} \ensuremath{\|}D \ensuremath{-} d\ensuremath{\|}\ensuremath{\sp{2}}, with D replaced by D\ensuremath{\sb{2}}; S estimates \ensuremath{\|}D\ensuremath{\|}\ensuremath{\sp{2}}. The parts apply \ensuremath{\Pi}\ensuremath{\sp{\circ}} or \ensuremath{\bar{\Pi}} to d, D\ensuremath{\sb{1}} and D\ensuremath{\sb{2}}, with \ensuremath{\Pi}\ensuremath{\sp{\circ}} defined on the scored items of each panel.

\emph{Reference-noise energy.} Three estimators of Q = E\ensuremath{\|}K\ensuremath{\varepsilon}\ensuremath{\|}\ensuremath{\sp{2}} use the training halves. The cross-split estimator is the default; the third is for references that include contexts without halves (\emph{Default}, below).

\begin{itemize}
\tightlist
\item
  \emph{Cross-split:} for the two-split reference, \ensuremath{\hat{Q}}\ensuremath{\sb{\ensuremath{\times}}} = \ensuremath{\|}K(m\ensuremath{\sp{A}} \ensuremath{-} m\ensuremath{\sp{B}})/2\ensuremath{\|}\ensuremath{\sp{2}}, the energy of half the difference between the two half-references, a function of the training data alone. For either reference it is defined as \ensuremath{\hat{Q}}\ensuremath{\sb{\ensuremath{\times}}} = S \ensuremath{-} S\ensuremath{\sb{\ensuremath{\times}}}, with S\ensuremath{\sb{\ensuremath{\times}}} = \ensuremath{\tfrac{1}{2}}{[}\ensuremath{\langle}K(Y\ensuremath{\sb{1}} \ensuremath{-} m\ensuremath{\sp{A}}), K(Y\ensuremath{\sb{2}} \ensuremath{-} m\ensuremath{\sp{B}})\ensuremath{\rangle} + \ensuremath{\langle}K(Y\ensuremath{\sb{1}} \ensuremath{-} m\ensuremath{\sp{B}}), K(Y\ensuremath{\sb{2}} \ensuremath{-} m\ensuremath{\sp{A}})\ensuremath{\rangle}{]}; for the two-split reference the two forms agree exactly.
\item
  \emph{Subtraction:} \ensuremath{\hat{Q}}\ensuremath{\sb{\ensuremath{-}}} = f \ensuremath{\Sigma}\ensuremath{\sb{l}} \ensuremath{\|}K(Y\ensuremath{\sp{A}}\ensuremath{\sb{l}} \ensuremath{-} Y\ensuremath{\sp{B}}\ensuremath{\sb{l}})\ensuremath{\|}\ensuremath{\sp{2}}/L\ensuremath{\sp{2}}, with f = \ensuremath{\tfrac{1}{4}} (two-split) or \ensuremath{\tfrac{1}{2}} (one-split).
\item
  \emph{Subtraction with contexts without halves:} when some training contexts have only a full-data response with squared standard errors se\ensuremath{\sp{2}}, \ensuremath{\hat{Q}}\ensuremath{\sb{\ensuremath{-}}}\ensuremath{\sp{+}} has two components: the subtraction term of the contexts with halves, and, for the others, their se\ensuremath{\sp{2}} summed over features and spread evenly over them. In both, item t is divided by n\ensuremath{\sb{t}}\ensuremath{\sp{2}}, the squared number of training contexts averaged at that item (formula and order of operations in Supplementary Section S2.3). It assumes that the deposited se\ensuremath{\sp{2}} capture the same noise as the halves (cell sampling) and treats them as fixed; it is an approximation, with no bias or variance result.
\end{itemize}

\emph{Default.} Use \ensuremath{\hat{Q}}\ensuremath{\sb{\ensuremath{\times}}} when every training context has halves; it needs only (B1). Use \ensuremath{\hat{Q}}\ensuremath{\sb{\ensuremath{-}}}\ensuremath{\sp{+}} when the reference includes contexts without halves, where \ensuremath{\hat{Q}}\ensuremath{\sb{\ensuremath{\times}}} measures the noise of a different mean. A diagnostic for this is r\ensuremath{\sb{0}} = \ensuremath{\|}\ensuremath{\Pi}\ensuremath{\sp{\circ}}K(m \ensuremath{-} (m\ensuremath{\sp{A}} + m\ensuremath{\sp{B}})/2)\ensuremath{\|}\ensuremath{\sp{2}}/\ensuremath{\|}\ensuremath{\Pi}\ensuremath{\sp{\circ}}K(m\ensuremath{\sp{A}} \ensuremath{-} m\ensuremath{\sp{B}})/2\ensuremath{\|}\ensuremath{\sp{2}}, the energy of the mismatch between the reference and the half average relative to the half-difference noise; \ensuremath{\hat{Q}}\ensuremath{\sb{\ensuremath{\times}}} is used only when r\ensuremath{\sb{0}} is small (0.006 on the four lines, 0.47 on the Liu collection, an independent re-processing of the four screens with three others, where \ensuremath{\hat{Q}}\ensuremath{\sb{\ensuremath{-}}}\ensuremath{\sp{+}} is used; Section 8.5).

\emph{Corrected skill and aggregator.} \ensuremath{\hat{R}}*\ensuremath{\sb{c}} = \ensuremath{\Sigma}\ensuremath{\sb{j}} (N\ensuremath{\sb{cj}} \ensuremath{-} \ensuremath{\hat{Q}}\ensuremath{\sb{cj}})/\ensuremath{\Sigma}\ensuremath{\sb{j}} (S\ensuremath{\sb{cj}} \ensuremath{-} \ensuremath{\hat{Q}}\ensuremath{\sb{cj}}) = A\ensuremath{\sb{c}}/B\ensuremath{\sb{c}}, and \ensuremath{\hat{R}}* = C\ensuremath{\sp{-1}} \ensuremath{\Sigma}\ensuremath{\sb{c}} \ensuremath{\hat{R}}*\ensuremath{\sb{c}}; \ensuremath{\hat{R}}\ensuremath{\sb{c}} is the same with \ensuremath{\hat{Q}} = 0. Because N, S and \ensuremath{\hat{Q}} are summed before the ratio, the shift/item-specific split holds exactly within each context. A contrast between \ensuremath{\hat{y}} and \ensuremath{\hat{y}}\ensuremath{\sb{0}} is the per-context difference \ensuremath{\hat{\Delta}}\ensuremath{\sb{c}} = \ensuremath{\Sigma}\ensuremath{\sb{j}}{[}N\ensuremath{\sb{cj}}(\ensuremath{\hat{y}}) \ensuremath{-} N\ensuremath{\sb{cj}}(\ensuremath{\hat{y}}\ensuremath{\sb{0}}){]}/B\ensuremath{\sb{c}}, averaged in the same way; on the R scale B\ensuremath{\sb{c}} is replaced by \ensuremath{\Sigma}\ensuremath{\sb{j}} S\ensuremath{\sb{cj}}.

\emph{Training-only comparators.} Four rules shrink the item-specific part \ensuremath{\Pi}\ensuremath{\sp{\circ}}m and keep the shift; none uses data from the new context. With E\ensuremath{\sb{g}} = \ensuremath{\|}\ensuremath{\Pi}\ensuremath{\sp{\circ}}m\ensuremath{\sb{g}}\ensuremath{\|}\ensuremath{\sp{2}} for feature g:

\begin{itemize}
\tightlist
\item
  \emph{Empirical Bayes per gene (EB):} factor \ensuremath{\lambda}\ensuremath{\sb{g}} = max(0, 1 \ensuremath{-} \ensuremath{\hat{Q}}\ensuremath{\sp{\circ}}\ensuremath{\sb{g}}/E\ensuremath{\sb{g}}), with \ensuremath{\hat{Q}}\ensuremath{\sp{\circ}}\ensuremath{\sb{g}} the per-feature subtraction estimate.
\item
  \emph{SURE global:} one factor max(0, 1 \ensuremath{-} \ensuremath{\hat{Q}}\ensuremath{\sp{\circ}}/\ensuremath{\Sigma}\ensuremath{\sb{g}} E\ensuremath{\sb{g}}), the SURE-optimal scalar shrinkage factor: it minimises Stein's unbiased risk estimate \citep{stein1981estimation} among scalar factors for any noise covariance, since only the total noise energy enters; with heteroscedastic noise it is not optimal against rules with more than one factor.
\item
  \emph{CV global:} one factor \ensuremath{\lambda} = \ensuremath{\Sigma}\ensuremath{\sb{l}}\ensuremath{\langle}\ensuremath{\Pi}\ensuremath{\sp{\circ}}Y\ensuremath{\sb{l}}, \ensuremath{\Pi}\ensuremath{\sp{\circ}}m\ensuremath{\sb{(\ensuremath{-}l)}}\ensuremath{\rangle}/\ensuremath{\Sigma}\ensuremath{\sb{l}}\ensuremath{\|}\ensuremath{\Pi}\ensuremath{\sp{\circ}}m\ensuremath{\sb{(\ensuremath{-}l)}}\ensuremath{\|}\ensuremath{\sp{2}}, chosen by leave-one-training-context-out cross-validation, with m\ensuremath{\sb{(\ensuremath{-}l)}} the mean of the other training contexts; it targets a new context, not m*.
\item
  \emph{CV per gene:} the same ratio computed per feature and clipped to {[}0, 1{]}.
\end{itemize}

The predictions are m \ensuremath{-} (1 \ensuremath{-} \ensuremath{\lambda})\ensuremath{\Pi}\ensuremath{\sp{\circ}}m with the factor of each rule. These four rules are the comparator class of this paper, and every claim of a gain over training-only rules is limited to it. Two richer rules, a heteroscedastic SURE shrinkage \citep{xie2012sure} and a low-rank reference, were weaker than the per-gene CV rule in every line (Section 8.3). We recommend pre-specifying one primary comparator, as in the Emerald Bay analysis (a pooled drug screen of 43 cell lines; Section 8.6), and reporting the others beside it.

\emph{Stability: flag, never drop.} A rule that flags contexts from their own \ensuremath{\hat{q}}\ensuremath{\sb{c}} or S\ensuremath{\sb{c}} (such as the per-context rule of Supplementary Section S4.7) selects on the statistic (Section 7.4), so flagged contexts stay in every mean. As a pragmatic diagnostic, not a statistical boundary: if the Fieller statistic g\ensuremath{\sb{F}} of Section 6.4 is at least 1, the mean yardstick is not bounded away from zero; the mean is then not reported as a stable ratio-scale estimate, and the energy contrast \ensuremath{\bar{A}} is reported in its place; with C \ensuremath{\geq} 8 we also report the ratio of means with its Fieller set when g\ensuremath{\sb{F}} \ensuremath{\geq} 0.25 (a threshold from our simulator only, Section 7.4). If B\ensuremath{\sb{c}} \ensuremath{\leq} 0 in any context, \ensuremath{\hat{R}}*\ensuremath{\sb{c}} is undefined there; the mean of per-context \ensuremath{\hat{R}}* for that part is then not reported, with R and \ensuremath{\bar{A}} in its place (the Emerald Bay shift part and the coarse fMRI atlas; Sections 8.6 and 9). These two rules select the reported estimand on a statistic; the composite procedure was not studied (Section 6.1).

\begin{tcolorbox}[breakable,enhanced jigsaw,colback=white,colframe=black!45,boxrule=0.5pt,arc=0pt,left=5pt,right=5pt,top=4pt,bottom=4pt,fontupper=\small]
\setlength{\parindent}{0pt}\setlength{\parskip}{3pt}
\textbf{Box 2. Using the correction.} The steps of an analysis, with the qualifiers of the sections they point to. The box is a guide: Sections 6.4 and 10 remain the authoritative statements of the decision rule and of what to report.

\begin{enumerate}
\tightlist
\item
  \emph{Plan.} Before any fold is scored, the comparators, the scale (R\ensuremath{\sp{\circ}}*), the panel size and the level are named (Section 6.4). We recommend pre-specifying one primary comparator and reporting the others beside it (above). Contrasts with a comparator chosen on the same folds, other scales and secondary panel sizes are descriptive (Section 6.4).
\item
  \emph{Reference-noise energy.} Use \ensuremath{\hat{Q}}\ensuremath{\sb{\ensuremath{\times}}} when every training context has halves; it needs only (B1). Use \ensuremath{\hat{Q}}\ensuremath{\sb{\ensuremath{-}}}\ensuremath{\sp{+}} when the reference includes contexts without halves; \ensuremath{\hat{Q}}\ensuremath{\sb{\ensuremath{\times}}} is used only when r\ensuremath{\sb{0}} is small (above). \ensuremath{\hat{Q}}\ensuremath{\sb{\ensuremath{-}}}\ensuremath{\sp{+}} is an approximation, with no bias or variance result (above).
\item
  \emph{Level.} Compute \ensuremath{\hat{R}}*\ensuremath{\sb{c}}, \ensuremath{\hat{R}}\ensuremath{\sb{c}} and \ensuremath{\hat{q}} per context, and their equal-weight means over contexts (Sections 3.5 and 4); flagged contexts stay in every mean (\emph{Stability: flag, never drop}, above). If the Fieller statistic g\ensuremath{\sb{F}} \ensuremath{\geq} 1, or some B\ensuremath{\sb{c}} \ensuremath{\leq} 0, the mean of \ensuremath{\hat{R}}*\ensuremath{\sb{c}} is not reported as a ratio-scale estimate; \ensuremath{\bar{A}} (and R) are reported in its place (\emph{Stability}, above).
\item
  \emph{Decision quantity.} The contrast with pre-specified training-only comparators, on the R* scale with per-context values, with the q-free R-scale contrast and the energy contrast as checks (Sections 6.4 and 10).
\item
  \emph{Intervals.} With one training set shared by all contexts, the context t-interval with the q-term (Section 6.2). Under leave-one-context-out, the usual, Nadeau--Bengio and nested intervals side by side, the nested one with the weight L \ensuremath{-} 1 beside L, and, for the procedure-level target U, the jackknife interval (Algorithm 1, Section 6.3). Coverage is proved only to first order, with one shared training set and Gaussian context effects (Proposition 7); every leave-one-context-out interval, the nested one included, rests on simulation, and the bias of its pair term can have either sign (Sections 6.1 and 6.3).
\item
  \emph{Decision.} The decision rule of Section 6.4: contexts exchangeable (B5), so that with contexts from several studies no contrast is called resolved; a plan fixed in advance; at least eight contexts (a convention, not a derived boundary; with fewer, every interval is a description); and an interval above zero for every comparator.
\item
  \emph{Report} what Section 10 lists: claims as gains over the comparator class, not as the value of the new-context measurements; R, R* and \ensuremath{\hat{q}}; how m* was constructed; the population of contexts represented; and claims about contexts from new studies only with three or more held-out studies (leave-one-study-out).
\end{enumerate}

\end{tcolorbox}

\section{Properties}

Proofs are in Supplementary Section S2 unless they take one line. Table 3 lists the conditions and the conditioning that each result uses; its ``In practice'' column states each condition in terms of the design.

\emph{Overview.} Proposition 1 shows that the split into shift and item-specific parts is exact for sums. Proposition 2 gives what the split-sample numerator N and yardstick S estimate; its part (c) is the diagnosis: the yardstick's expectation contains the reference-noise energy Q, because \ensuremath{\varepsilon} is the same on both sides. Proposition 3 shows that the correction is exact given the realised noise share and keeps rankings within a context, and that the cross-split \ensuremath{\hat{Q}}\ensuremath{\sb{\ensuremath{\times}}} is unbiased for Q marginally over the training noise (\ensuremath{\hat{Q}}\ensuremath{\sb{\ensuremath{-}}} under (B2) as well). Proposition 4 gives the error of \ensuremath{\hat{Q}} and the covariance that this error induces between contexts scored against the same training data, which the q-term of Section 6.2 estimates. Part (e) of Proposition 2 is a second-order approximation for the ratio, and part (e) of Proposition 3 a small-error approximation that gives the q-induced standard error used in Section 6.2; both are stated in Supplementary Section S9.2.

\begingroup\small\setlength{\tabcolsep}{3.0pt}
\renewcommand{\arraystretch}{1.0}
\setlength{\LTpre}{8pt}\setlength{\LTpost}{6pt}
\begin{longtable}{@{}>{\raggedright\arraybackslash}p{27.4pt}>{\raggedright\arraybackslash}p{171.3pt}>{\raggedright\arraybackslash}p{128.1pt}>{\raggedright\arraybackslash}p{89.2pt}@{}}
\multicolumn{4}{@{}p{434.0pt}@{}}{\small\textbf{Table~3.}~Conditions.\strut} \\[3pt]
\toprule
Label & Condition & In practice & Used by \\
\midrule
\endfirsthead
\toprule
Label & Condition & In practice & Used by \\
\midrule
\endhead
(A0) & training data independent of the new context's cells, given \ensuremath{\mathcal{S}}\ensuremath{\sb{c}} and the noise-free training responses & the training contexts are separate experiments & Prop. 2(c), 3(c)--(d), 4 \\
(A1) & E{[}e\ensuremath{\sb{2}} \textbar{} \ensuremath{\mathcal{F}}\ensuremath{\sb{1}}{]} = 0 & disjoint cells; no input of \ensuremath{\hat{y}} reads side 2 (one exception on the four lines, Section 8.1) & Prop. 2(a) \\
(A2) & E{[}e\ensuremath{\sb{1}} \textbar{} \ensuremath{\mathcal{S}}\ensuremath{\sb{c}}, training data{]} = 0 & side 1's noise has mean zero & Prop. 2(b) \\
(A3) & equal side means, \ensuremath{\mu}\ensuremath{\sb{1c}} = \ensuremath{\mu}\ensuremath{\sb{2c}} & sides are exchangeable (cell halves; randomised repeats) & Prop. 2(b)--(c) \\
(A4) & d independent of side 1's noise on the scored items & side noise independent across items apart from side 1's control mean, which \ensuremath{\Pi}\ensuremath{\sp{\circ}} removes & Prop. 2(e) \\
(B1) & the two training halves are independent, with equal expectations & cell halves; replicates only if they differ by noise alone & Prop. 3(d), 4 \\
(B2) & equal half sizes and noise covariances; independent training contexts & balanced halves & \ensuremath{\hat{Q}}\ensuremath{\sb{\ensuremath{-}}} \\
(B3) & equal noise covariances across training contexts & equal cell counts per context & \ensuremath{\hat{T}}\ensuremath{\sb{U}} of Prop. 4(d), with the equal half covariances of (B2) \\
(B4) & new contexts independent and exchangeable given the training data & separate experiments & Prop. 4(c) \\
(B5) & training and new contexts are independent draws from one population & contexts not chosen differently; no study structure & \ensuremath{\hat{D}} of Prop. 4(d); nested interval (Section 6.3) \\
(B6) & per-item noise covariances proportional across training contexts, \ensuremath{\Sigma}\ensuremath{\sb{l,b}} = s\ensuremath{\sb{l,b}} \ensuremath{\Omega}\ensuremath{\sb{b}} & contexts differ in cell counts, not in the shape of their per-item noise & same-context terms of the leave-one-out plug-in (Section 6.2) \\
(F) & the fold statistic, including the comparator of a contrast, is fixed before any fold is scored & pre-specified plan; a comparator chosen as best on the same folds violates it & Props 5--6 \\
(H1) & X\ensuremath{\sb{c}} = \ensuremath{\bar{\theta}}\ensuremath{\sb{L}} + a(\ensuremath{\tilde{Z}}\ensuremath{\sb{c}}) + \ensuremath{\Sigma}\ensuremath{\sb{l\ensuremath{\neq}c}} b(Z\ensuremath{\sb{l}}); removing a training context leaves a unchanged and scales the others' effects by L/(L \ensuremath{-} 1) & exact when the reference enters linearly and does not interact with the held-out context; approximate for \ensuremath{\hat{Q}} (quadratic in the training contexts), ratios, fitted shrinkage and panel predictors & Prop. 6(a) \\
(H2) & L\ensuremath{\cdot}b\ensuremath{\sb{L}} = (L \ensuremath{-} 1)\ensuremath{\cdot}b\ensuremath{\sb{L\ensuremath{-}1}}: one context's total training influence does not depend on L & statistics that depend on the training set through a mean & Prop. 6(b) \\
\botrule
\end{longtable}
\endgroup

\emph{Conditioning.} \ensuremath{\hat{Q}} is unbiased for Q\ensuremath{\sb{\mathrm{eff}}} only on average over the training noise (Section 6.1). For equal-covariance Gaussian halves the two-split \ensuremath{\hat{Q}}\ensuremath{\sb{\ensuremath{\times}}} is even independent of the realised Q\ensuremath{\sb{\mathrm{eff}}}, so no function of the split differences can track it: the loss of coverage given the training data is a property of the estimand, not of the estimator.

\begin{tcolorbox}[breakable,enhanced jigsaw,colback=white,colframe=black!45,boxrule=0.5pt,arc=0pt,left=5pt,right=5pt,top=4pt,bottom=4pt,fontupper=\small]
\setlength{\parindent}{0pt}\setlength{\parskip}{3pt}
\textbf{Proposition 1 (exact split).} \ensuremath{\Pi}\ensuremath{\sp{\circ}} is an orthogonal projector on K-supported arrays, so N = \ensuremath{\Pi}\ensuremath{\sp{\circ}}N + \ensuremath{\bar{\Pi}}N, S = \ensuremath{\Pi}\ensuremath{\sp{\circ}}S + \ensuremath{\bar{\Pi}}S and \ensuremath{\hat{Q}} = \ensuremath{\Pi}\ensuremath{\sp{\circ}}\ensuremath{\hat{Q}} + \ensuremath{\bar{\Pi}}\ensuremath{\hat{Q}}, and \ensuremath{\hat{R}} = \ensuremath{\bar{w}}(\ensuremath{\bar{\Pi}}N/\ensuremath{\bar{\Pi}}S) + (1 \ensuremath{-} \ensuremath{\bar{w}})\ensuremath{\hat{R}}\ensuremath{\sp{\circ}} with \ensuremath{\bar{w}} = \ensuremath{\bar{\Pi}}S/S; likewise for the population and corrected scores and for the per-context aggregator, but not for a mean of per-panel ratios.

\end{tcolorbox}

\begin{tcolorbox}[breakable,enhanced jigsaw,colback=white,colframe=black!45,boxrule=0.5pt,arc=0pt,left=5pt,right=5pt,top=4pt,bottom=4pt,fontupper=\small]
\setlength{\parindent}{0pt}\setlength{\parskip}{3pt}
\textbf{Proposition 2 (split-sample inner products).} Let \ensuremath{\Pi} be I, \ensuremath{\Pi}\ensuremath{\sp{\circ}} or \ensuremath{\bar{\Pi}}. (a) Under (A1), E{[}\ensuremath{\Pi}N \textbar{} \ensuremath{\mathcal{F}}\ensuremath{\sb{1}}{]} = \ensuremath{\|}\ensuremath{\Pi}D\ensuremath{\|}\ensuremath{\sp{2}} R\ensuremath{\sb{\ensuremath{\Pi}}} exactly, for every \ensuremath{\hat{y}} built from side 1 and the training data. (b) Under (A1)--(A3), E{[}\ensuremath{\Pi}S \textbar{} \ensuremath{\mathcal{S}}\ensuremath{\sb{c}}, training data{]} = \ensuremath{\|}\ensuremath{\Pi}D\ensuremath{\|}\ensuremath{\sp{2}}. (c) Under (A0)--(A3), marginally over the training noise, E \ensuremath{\Pi}S = \ensuremath{\|}\ensuremath{\Pi}D*\ensuremath{\|}\ensuremath{\sp{2}} + Q\ensuremath{\sb{\ensuremath{\Pi}}}; given \ensuremath{\varepsilon}, E{[}\ensuremath{\Pi}S \textbar{} \ensuremath{\varepsilon}{]} = \ensuremath{\|}\ensuremath{\Pi}D*\ensuremath{\|}\ensuremath{\sp{2}} + \ensuremath{\|}\ensuremath{\Pi}K\ensuremath{\varepsilon}\ensuremath{\|}\ensuremath{\sp{2}} \ensuremath{-} 2\ensuremath{\langle}\ensuremath{\Pi}D*, \ensuremath{\Pi}K\ensuremath{\varepsilon}\ensuremath{\rangle}. (d) A component of \ensuremath{\mathcal{S}}\ensuremath{\sb{c}} counted as noise, or unequal side means, adds the terms given in Supplementary Section S2.2. (e) \emph{Ratio, second order:} under (A1)--(A4) and isotropic side noise of variance \ensuremath{\sigma}\ensuremath{\sp{2}} per entry, in terms of n\ensuremath{\sb{\ensuremath{\Pi}}}, the rank of \ensuremath{\Pi}, and \ensuremath{\tau} = \ensuremath{\|}\ensuremath{\Pi}D\ensuremath{\|}\ensuremath{\sp{2}}/(n\ensuremath{\sb{\ensuremath{\Pi}}}\ensuremath{\sigma}\ensuremath{\sp{2}}) (details: Supplementary Section S9.2).

\end{tcolorbox}

\begin{tcolorbox}[breakable,enhanced jigsaw,colback=white,colframe=black!45,boxrule=0.5pt,arc=0pt,left=5pt,right=5pt,top=4pt,bottom=4pt,fontupper=\small]
\setlength{\parindent}{0pt}\setlength{\parskip}{3pt}
\textbf{Proposition 3 (reference-side attenuation correction).} Let Q\ensuremath{\sb{\mathrm{eff}}} = \ensuremath{\|}D\ensuremath{\|}\ensuremath{\sp{2}} \ensuremath{-} \ensuremath{\|}D*\ensuremath{\|}\ensuremath{\sp{2}} = \ensuremath{\|}K\ensuremath{\varepsilon}\ensuremath{\|}\ensuremath{\sp{2}} \ensuremath{-} 2\ensuremath{\langle}D*, K\ensuremath{\varepsilon}\ensuremath{\rangle} and q\ensuremath{\sb{\mathrm{eff}}} = Q\ensuremath{\sb{\mathrm{eff}}}/\ensuremath{\|}D\ensuremath{\|}\ensuremath{\sp{2}}. (a) The prediction error does not involve the reference: d \ensuremath{-} D = K(\ensuremath{\hat{y}} \ensuremath{-} \ensuremath{\mu}\ensuremath{\sb{c}}). Hence, exactly, for every prediction and each part,

\[R^{*}=1-\frac{1-R}{1-q_{\mathrm{eff}}},\qquad R-R^{*}=q_{\mathrm{eff}}\,(1-R^{*}).\]

(b) For a fixed context, panel and item set, R \ensuremath{\mapsto} R* is the same increasing affine map for every prediction; rankings and the signs of contrasts are kept, contrasts are multiplied by 1/(1 \ensuremath{-} q\ensuremath{\sb{\mathrm{eff}}}), and m scores \ensuremath{-}q\ensuremath{\sb{\mathrm{eff}}}/(1 \ensuremath{-} q\ensuremath{\sb{\mathrm{eff}}}). (c) Under (A0), with D* fixed, E Q\ensuremath{\sb{\mathrm{eff}}} = Q. (d) \emph{Unbiased estimation of Q.} Under (A0) and (B1), E \ensuremath{\hat{Q}}\ensuremath{\sb{\ensuremath{\times}}} = Q marginally over the training noise, for both references. Given the training data, \ensuremath{\hat{Q}}\ensuremath{\sb{\ensuremath{\times}}} targets \ensuremath{\|}(\ensuremath{\varepsilon}\ensuremath{\sb{A}} \ensuremath{-} \ensuremath{\varepsilon}\ensuremath{\sb{B}})/2\ensuremath{\|}\ensuremath{\sp{2}} (two-split) or \ensuremath{\langle}D* \ensuremath{-} \ensuremath{\varepsilon}\ensuremath{\sb{A}}, \ensuremath{\varepsilon}\ensuremath{\sb{B}} \ensuremath{-} \ensuremath{\varepsilon}\ensuremath{\sb{A}}\ensuremath{\rangle} (one-split), not Q\ensuremath{\sb{\mathrm{eff}}}. \ensuremath{\hat{Q}}\ensuremath{\sb{\ensuremath{-}}} is unbiased for Q if, in addition, (B2) holds. (e) \emph{Error of \ensuremath{\hat{Q}}, an approximation for small relative errors,} not moments of \ensuremath{\hat{R}}*; it gives the q-induced standard error (details: Supplementary Section S9.2).

\end{tcolorbox}

\emph{Which parts are unbiased.} In short, marginally over the side and training noise, the corrected numerator and denominator are each unbiased, but their ratio is not: E{[}N \ensuremath{-} \ensuremath{\hat{Q}}{]} = E{[}\ensuremath{\|}D*\ensuremath{\|}\ensuremath{\sp{2}} \ensuremath{-} W{]} and E{[}S \ensuremath{-} \ensuremath{\hat{Q}}{]} = E\ensuremath{\|}D*\ensuremath{\|}\ensuremath{\sp{2}} (Propositions 2(a), 3(c)--(d)): statements about the numerator and the denominator separately. The ratio of their averages \ensuremath{\bar{A}}/\ensuremath{\bar{B}} is not itself unbiased, and with one training draw it is not consistent for the marginal ratio of expectations (Table 2). The unnormalised \ensuremath{\bar{A}} estimates E\ensuremath{\sb{c}}(\ensuremath{\|}D*\ensuremath{\sb{c}}\ensuremath{\|}\ensuremath{\sp{2}} \ensuremath{-} W\ensuremath{\sb{c}}) without bias, marginally over the training noise (Section 6.4).

\begin{tcolorbox}[breakable,enhanced jigsaw,colback=white,colframe=black!45,boxrule=0.5pt,arc=0pt,left=5pt,right=5pt,top=4pt,bottom=4pt,fontupper=\small]
\setlength{\parindent}{0pt}\setlength{\parskip}{3pt}
\textbf{Proposition 4 (error of the reference-noise estimate).} Assume (A0) and (B1), let b = 0 (two-split) or 1 (one-split), and take all vectors after K (and \ensuremath{\Pi}\ensuremath{\sp{\circ}} for the item-specific part). (a) Exactly, \ensuremath{\hat{Q}}\ensuremath{\sb{\ensuremath{\times}}} \ensuremath{-} Q\ensuremath{\sb{\mathrm{eff}}} = \ensuremath{-}\ensuremath{\langle}\ensuremath{\varepsilon}\ensuremath{\sb{A}}, \ensuremath{\varepsilon}\ensuremath{\sb{B}}\ensuremath{\rangle} + \ensuremath{\langle}D*, \ensuremath{\varepsilon}\ensuremath{\sb{A}} + \ensuremath{\varepsilon}\ensuremath{\sb{B}}\ensuremath{\rangle} + b\ensuremath{\cdot}\ensuremath{\tfrac{1}{2}}\ensuremath{\langle}e\ensuremath{\sb{1}} + e\ensuremath{\sb{2}}, \ensuremath{\varepsilon}\ensuremath{\sb{B}} \ensuremath{-} \ensuremath{\varepsilon}\ensuremath{\sb{A}}\ensuremath{\rangle}, with \ensuremath{\varepsilon}\ensuremath{\sb{A}}, \ensuremath{\varepsilon}\ensuremath{\sb{B}} the noise of m\ensuremath{\sp{A}}, m\ensuremath{\sp{B}}. (b) The three terms are uncorrelated with mean zero given D*, and Var(\ensuremath{\hat{Q}}\ensuremath{\sb{\ensuremath{\times}}} \ensuremath{-} Q\ensuremath{\sb{\mathrm{eff}}} \textbar{} D*) = tr(\ensuremath{\Sigma}\ensuremath{\sb{A}}\ensuremath{\Sigma}\ensuremath{\sb{B}}) + D*\ensuremath{\sp{\mathsf{T}}}(\ensuremath{\Sigma}\ensuremath{\sb{A}} + \ensuremath{\Sigma}\ensuremath{\sb{B}})D* + b\ensuremath{\cdot}\ensuremath{\tfrac{1}{4}}tr{[}(\ensuremath{\Sigma}\ensuremath{\sb{1}} + \ensuremath{\Sigma}\ensuremath{\sb{2}})(\ensuremath{\Sigma}\ensuremath{\sb{A}} + \ensuremath{\Sigma}\ensuremath{\sb{B}}){]}, with \ensuremath{\Sigma}\ensuremath{\sb{A}}, \ensuremath{\Sigma}\ensuremath{\sb{B}}, \ensuremath{\Sigma}\ensuremath{\sb{h}} the noise covariances. (c) If C new contexts share the training data, are scored on one common set of entries (one mask and one centring) and satisfy (B4), the errors of \ensuremath{\hat{Q}}\ensuremath{\sb{\ensuremath{\times}}} in contexts c \ensuremath{\neq} c\ensuremath{'} have covariance

\[V_q=\mathrm{tr}(\Sigma_A\Sigma_B)+\Delta^{\mathsf T}(\Sigma_A+\Sigma_B)\Delta ,\qquad \Delta=\mathrm{E}[D^{*}_c\mid\text{training truths}].\]

(d) \emph{Plug-in.} With d\ensuremath{\sb{l}} = K(Y\ensuremath{\sp{A}}\ensuremath{\sb{l}} \ensuremath{-} Y\ensuremath{\sp{B}}\ensuremath{\sb{l}}) on the scored items, u = m\ensuremath{\sp{A}} \ensuremath{-} m\ensuremath{\sp{B}}, and for two new contexts x = D\ensuremath{\sb{1c}} \ensuremath{-} D\ensuremath{\sb{1c\ensuremath{'}}}, y = D\ensuremath{\sb{2c}} \ensuremath{-} D\ensuremath{\sb{2c\ensuremath{'}}} (the reference cancels),

\[\hat T_U=\frac{1}{L^{4}}\,\frac{L}{L-1}\sum_{l\neq l'}\sum_{t}\frac{\langle d_{lt},d_{l't}\rangle^{2}}{4},\qquad \hat D=\frac{1}{L}\,\underset{c<c'}{\mathrm{mean}}\sum_{t}\frac{\langle x_t,u_t\rangle\langle y_t,u_t\rangle}{2},\qquad \hat V_q=\hat T_U+\hat D,\]

where \ensuremath{\langle}\ensuremath{\cdot},\ensuremath{\cdot}\ensuremath{\rangle} inside the sums is over the features of item t. With context-specific masks the trace term of (c) is tr(K\ensuremath{\sb{c}}\ensuremath{\Sigma}\ensuremath{\sb{AK}}\ensuremath{\sb{c\ensuremath{'}}}\ensuremath{\Sigma}\ensuremath{\sb{B}}). \ensuremath{\hat{T}}\ensuremath{\sb{U}} is unbiased for tr(\ensuremath{\Sigma}\ensuremath{\sb{A}}\ensuremath{\Sigma}\ensuremath{\sb{B}}) if the two halves of each training context have equal noise covariances and (B3) holds; it under-states it when (B3) fails, and over-states it when (B3) holds but the halves differ (Supplementary Section S2.5). In this per-item form it also needs split noise independent across items, which the full-array form (\ensuremath{\Sigma}\ensuremath{\sb{t}} replaced by one sum over all entries inside the square) does not. \ensuremath{\hat{D}} is unbiased for tr{[}(\ensuremath{\Sigma}\ensuremath{\sb{A}} + \ensuremath{\Sigma}\ensuremath{\sb{B}})\ensuremath{\Sigma}\ensuremath{\sb{\ensuremath{\mu}}}{]}/L, which equals the \ensuremath{\Delta} term averaged over training truths under (B5); it is not an estimate of the conditional \ensuremath{\Delta} term of (c), which is what target II with the training truths fixed requires.

\end{tcolorbox}

Parts (a)--(c) use only independence and second moments; only the cross-context covariance V\ensuremath{\sb{q}} is missed by the sample variance across contexts (Section 6.2). \emph{What \ensuremath{\hat{V}}\ensuremath{\sb{q}} estimates.} With one shared training set, the trace part and the \ensuremath{\Delta} part \emph{averaged over training truths}; \ensuremath{\hat{D}} matched the average \ensuremath{\Delta} term but was uncorrelated with the conditional one (Supplementary Table S23). The q-term can therefore be right on average over truths and wrong for a given set of them, though in simulation that cost little (Section 7.4). Under leave-one-context-out it estimates the trace part only (Section 6.2). No single inflation factor can replace it (Supplementary Section S2.4).

\section{Inference}

Section 6.1 states the unit of replication and what is proved. Section 6.2 gives the interval for contexts that share one training set, a t-interval with the q-term (a variance term for the error of \ensuremath{\hat{Q}} that all contexts share); Section 6.3 the nested interval for leave-one-context-out; Section 6.4 the decision scale and rule; and Section 6.5 first-order coverage of the interval of Section 6.2 under Gaussian context effects.

\subsection{Units, Conditioning and What Is Proved}

The held-out context is the unit of replication; panels within a context are repeated measurements. Given the training data, the part of \ensuremath{\hat{Q}} \ensuremath{-} Q\ensuremath{\sb{\mathrm{eff}}} common to all contexts is a fixed bias that the data cannot reveal. The q-term of Section 6.2 treats it as random, so the coverage it delivers is that of target II \emph{averaged over the training noise} (with the noise-free training responses fixed), not coverage given the realised training data, which is lower when \textbar \ensuremath{\hat{Q}} \ensuremath{-} Q\ensuremath{\sb{\mathrm{eff}}}\textbar{} is large (Table 2). The difference matters only when the common error is a material fraction of Q, as in the fMRI data.

\emph{What is proved and what is not.} In brief, the moments, the error of \ensuremath{\hat{Q}}, the variance decomposition and one exact pivot are proved under the conditions stated below. Coverage is proved only to first order (in the limit as every yardstick becomes precise, where the ratio does not obstruct it), for the context t-interval with one shared training set, under Gaussian context effects, when the common error is negligible or, under further conditions, the q-term is at least its variance (Proposition 7); that the plug-in q-term is large enough is proved only in a narrow regime. Elsewhere, at finite n\ensuremath{\sb{\ensuremath{\Pi}}}, and for every leave-one-out interval, coverage rests on simulation. In detail, the following are exact under the conditions of Table 3: the moments of N, S and \ensuremath{\hat{Q}} (Propositions 2--3), the error of \ensuremath{\hat{Q}} and its cross-context covariance for one common scored set (Proposition 4), and, for a pre-specified fold statistic with finite variance, the variance decomposition of the leave-one-out fold mean (Proposition 5(a)) and the exact t distribution of the influence-corrected pivot under additivity (H1: the fold statistic is additive in the held-out context and each training context; Table 3) with Gaussian test effects (Proposition 6(a)). An approximation for small relative errors of \ensuremath{\hat{Q}}: the q-term (Proposition 3(e)). Outside (H1) the influence correction rests on a stability assumption without a rate (Proposition 6(b)). The per-context ratios have no moments when their denominators can be near zero (Supplementary Section S2.10); Propositions 5--6 then concern the linearised fold statistic, and apply directly to the energy contrast (Section 6.3). The yardstick condition is met on the four lines and in the fMRI data (per-context CV of S\ensuremath{\sp{\circ}} at most 0.006 and 0.03), less so for single Emerald Bay lines (up to 0.17).

\emph{What the theory does not cover.} For the steps below the evidence is the simulations of Section 7, in one simulator family. The intervals used in the applications contain these steps, which none of these results analyses:

\begin{itemize}
\tightlist
\item
  (i) the truncations at zero of the q-term, of the Fieller term v and of \ensuremath{\hat{\gamma}};
\item
  (ii) the t reference on C \ensuremath{-} 1 degrees of freedom for a variance estimate that adds to s\ensuremath{\sp{2}} a q-term or a difference of two residual mean squares (no degrees of freedom are derived; in simulation the nested pivot matched a t distribution with 2.6 degrees of freedom at C = 4, against the 3 used (Supplementary Table S29));
\item
  (iii) the weight L on \ensuremath{\hat{\gamma}}, a rule fixed before its bias was derived (Section 6.3);
\item
  (iv) the leave-one-out plug-in of the q-term, and the covariance between a fold's error and the q-biases of the other folds, which no term estimates (Section 6.2);
\item
  (v) the change of the reported estimand when g\ensuremath{\sb{F}} \ensuremath{\geq} 1 or a denominator is not positive (Section 4), a selection on the statistic;
\item
  (vi) comparators chosen on the same folds;
\item
  (vii) the threshold of eight contexts in the decision rule, a convention, not a theorem (Section 6.4).
\end{itemize}

\subsection{Context t-Interval With the q-Term}

With few contexts the natural interval is a t-interval over the per-context values. Its sample variance already contains the part of the error of \ensuremath{\hat{Q}} that differs between contexts; it misses the part that all contexts share, because they are scored against the same training data. The q-term adds a first-order estimate of that shared part. In practice, use the plug-in q-term below (\emph{Training data shared by all contexts}) and, under leave-one-context-out, its leave-one-out form, which estimates the trace part only, misses a covariance and has no theory of its own (\emph{Leave-one-context-out}, below). How much the q-term matters depends on the effective number of noise dimensions (\emph{When the q-term matters}, below): at genome scale it is negligible, and in the fMRI data it is not (Section 1).

The \emph{context t-interval} uses t on C \ensuremath{-} 1 degrees of freedom over the per-context values \ensuremath{\hat{R}}*\ensuremath{\sb{c}}. Let \ensuremath{\zeta}\ensuremath{\sb{c}} = \ensuremath{-}(1 \ensuremath{-} \ensuremath{\hat{R}}*\ensuremath{\sb{c}}) \ensuremath{\hat{q}}\ensuremath{\sb{c}}/(1 \ensuremath{-} \ensuremath{\hat{q}}\ensuremath{\sb{c}}) be the derivative of \ensuremath{\hat{R}}*\ensuremath{\sb{c}} with respect to a relative error of \ensuremath{\hat{Q}}\ensuremath{\sb{c}} (for a contrast, \ensuremath{\zeta}\ensuremath{\sb{c}} = \ensuremath{\hat{\Delta}}\ensuremath{\sb{c}} \ensuremath{\hat{q}}\ensuremath{\sb{c}}/(1 \ensuremath{-} \ensuremath{\hat{q}}\ensuremath{\sb{c}})), and \ensuremath{\Sigma}\ensuremath{\sb{q,cc\ensuremath{'}}} the covariance of the relative errors of \ensuremath{\hat{Q}}\ensuremath{\sb{c}} and \ensuremath{\hat{Q}}\ensuremath{\sb{c\ensuremath{'}}}. The sample variance s\ensuremath{\sp{2}}\ensuremath{\sb{R}} already contains the per-context variance; what it misses is the covariance between contexts. To first order,

\[\mathrm{SE}^2=\frac{s^2_{R}}{C}+\max\Big\{0,\ \frac{1}{C(C-1)}\sum_{c\neq c'}\zeta_c\,\zeta_{c'}\,\Sigma_{q,cc'}\Big\}.\]

The truncation matters for contrasts whose \ensuremath{\zeta}\ensuremath{\sb{c}} change sign across contexts (Supplementary Table S2). With one shared training set and \ensuremath{\hat{V}}\ensuremath{\sb{q}} \ensuremath{\geq} 0, the all-entries form C\ensuremath{\sp{-2}}\ensuremath{\Sigma}\ensuremath{\sb{c,c\ensuremath{'}}}\ensuremath{\zeta}\ensuremath{\sb{c}}\ensuremath{\zeta}\ensuremath{\sb{c\ensuremath{'}}}\ensuremath{\Sigma}\ensuremath{\sb{q,cc\ensuremath{'}}} is never smaller and needs none (Supplementary Section S2.6); under leave-one-context-out only the off-diagonal form is available. We keep t on C \ensuremath{-} 1 degrees of freedom although the q-term is not estimated with them: a Satterthwaite version was not uniformly better (Supplementary Section S4.5).

\emph{Training data shared by all contexts.} By Proposition 4(c), \ensuremath{\Sigma}\ensuremath{\sb{q,cc\ensuremath{'}}} = V\ensuremath{\sb{q}}/(Q\ensuremath{\sb{c}}Q\ensuremath{\sb{c\ensuremath{'}}}), estimated by \ensuremath{\hat{V}}\ensuremath{\sb{q}}/(\ensuremath{\hat{Q}}\ensuremath{\sb{c}}\ensuremath{\hat{Q}}\ensuremath{\sb{c\ensuremath{'}}}), with the per-item \ensuremath{\hat{T}}\ensuremath{\sb{U}} when items have independent noise and the full-array form when they share control pools. The q-term is then the plug-in times an estimate of the squared mean weight, noisy with few contexts when the weights differ much: since \ensuremath{\zeta}\ensuremath{\sb{c}}/\ensuremath{\hat{Q}}\ensuremath{\sb{c}} = \ensuremath{-}(1 \ensuremath{-} \ensuremath{\hat{R}}*\ensuremath{\sb{c}})/B\ensuremath{\sb{c}} =: \ensuremath{-}\ensuremath{\hat{w}}\ensuremath{\sb{c}}, it equals \ensuremath{\hat{V}}\ensuremath{\sb{q}}\ensuremath{\cdot}{[}C(C \ensuremath{-} 1){]}\ensuremath{\sp{-1}}\ensuremath{\Sigma}\ensuremath{\sb{c\ensuremath{\neq}c\ensuremath{'}}}\ensuremath{\hat{w}}\ensuremath{\sb{c}}\ensuremath{\hat{w}}\ensuremath{\sb{c\ensuremath{'}}}.

\emph{An alternative, conditional q-term.} A U-statistic \ensuremath{\hat{v}}\ensuremath{\sb{c}} that estimates the variance v\ensuremath{\sb{n}} of Proposition 7(c) given the training truths removed the plug-in's bias with unequal noise shapes and a shifted population, but was 23 to 61 times too large with t\ensuremath{\sb{3}} noise and has no leave-one-out form (Supplementary Section S2.12, Table S13); it was not applied to the real data.

\emph{Leave-one-context-out.} When each context is held out in turn, two held-out contexts share L \ensuremath{-} 1 of their L training contexts. The leave-one-out plug-in estimates only the trace part of their covariance, item by item from products of the split differences of distinct training contexts, with same-context terms that rest on (B6) and on an estimated shape factor; omitting the \ensuremath{\Delta} part is conservative only on average over training truths. \emph{This plug-in has no theory of its own.} In simulation for m it was 24--50\% too small with (B6) violated, which lowered the coverage of the context t-interval by 0.003--0.012 (q-term 10--26\% of SE\ensuremath{\sp{2}}) and of the nested interval by at most 0.004, against the same intervals with the exact trace part. When a context's sides are the same cells as its training halves, as here, its fold error is also correlated with the other folds' q-biases: for m, the only predictor for which we derived it, a positive first-order covariance that no term estimates (by the formula about 1\% of SE\ensuremath{\sp{2}} in the eight-subject fMRI data and 11--19\% in the four-subject pilot; in simulation up to twice the formula's prediction with unequal cell counts, and 9--20\% of the variance of the fold mean in three of four settings with (B6) violated); for panel predictors and contrasts further terms enter that we have not derived. The leave-one-out variance estimate is therefore not a complete first-order one in the design of the applications, and the interval is supported empirically, for the predictor classes and noise designs simulated (whose coverages include this covariance), not as a general first-order correction (details: Supplementary Section S9.3).

\emph{When the q-term matters.} With n\ensuremath{\sb{\mathrm{eff}}} = (tr \ensuremath{\Sigma})\ensuremath{\sp{2}}/tr \ensuremath{\Sigma}\ensuremath{\sp{2}} effective noise dimensions, the q-term's SD on a mean of C contexts is about \textbar \ensuremath{\bar{\zeta}}\textbar\ensuremath{\cdot}(2/\ensuremath{\surd}n\ensuremath{\sb{\mathrm{eff}}})\ensuremath{\cdot}f (f = 1 for one shared training set, (L \ensuremath{-} 1)/L under leave-one-out), counting the trace part only. It does not shrink with C and adds more than 10\% to the standard error when n\ensuremath{\sb{\mathrm{eff}}} is below about 430 for m and 80 for PACT on the four lines (Supplementary Section S4.12), against n\ensuremath{\sb{\mathrm{eff}}} \ensuremath{\approx} 2 \ensuremath{\times} 10\ensuremath{\sp{5}} there and 3 \ensuremath{\times} 10\ensuremath{\sp{3}} in the fMRI data. These thresholds are for the four lines: they scale with (\textbar \ensuremath{\bar{\zeta}}\textbar f\ensuremath{\surd}C/s)\ensuremath{\sp{2}}, s the SD of the per-context values, so they grow with \textbar \ensuremath{\bar{\zeta}}\textbar{} (which grows with q, and with 1 \ensuremath{-} R* for a single predictor or \textbar \ensuremath{\Delta}\textbar{} for a contrast) and fall as contexts spread more; they concern the share of the standard error, whereas Section 1 quotes shares of the interval variance.

\subsection{A Nested Interval for Leave-One-Context-Out}

\emph{In brief.} Under leave-one-context-out the folds share training contexts, so their errors are correlated and the usual t-interval over folds is too narrow, in our simulations most of all for contrasts. The dependence starts with how a held-out context interacts with each training context (the training contexts' own effects are shared too, but they belong to the conditional target, Proposition 5(b)). Refits that leave out a second context measure how much each context changes the other folds; the nested interval uses them to correct the variance (Algorithm 1). We give the procedure and its use first, then the theory: a variance decomposition (Proposition 5), influence-corrected pseudo-values (Proposition 6), and an estimate of the pair interaction with its bias.

\begin{tcolorbox}[breakable,enhanced jigsaw,colback=white,colframe=black!45,boxrule=0.5pt,arc=0pt,left=5pt,right=5pt,top=4pt,bottom=4pt,fontupper=\small]
\setlength{\parindent}{0pt}\setlength{\parskip}{3pt}
\textbf{Algorithm 1 (nested interval).} Input: C \ensuremath{\geq} 4 contexts, a pre-specified fold statistic X\ensuremath{\sb{c}} for every fold, and the panels of every fold. (i) For every ordered pair (c, c\ensuremath{'}), c \ensuremath{\neq} c\ensuremath{'}, refit everything in fold c with context c\ensuremath{'} also removed from the training set (reference, \ensuremath{\hat{Q}}, comparator, panel predictor; L \ensuremath{-} 1 training contexts) and re-score fold c on the same panels: X\ensuremath{\sb{c}}\ensuremath{\sp{(\ensuremath{-}c\ensuremath{'})}}. (ii) \ensuremath{\delta}\ensuremath{\sb{c\ensuremath{'}c}} = X\ensuremath{\sb{c\ensuremath{'}}} \ensuremath{-} X\ensuremath{\sb{c\ensuremath{'}}}\ensuremath{\sp{(\ensuremath{-}c)}}; I\ensuremath{\sb{c}} = \ensuremath{\Sigma}\ensuremath{\sb{c\ensuremath{'}\ensuremath{\neq}c}} \ensuremath{\delta}\ensuremath{\sb{c\ensuremath{'}c}}; \ensuremath{\tilde{X}}\ensuremath{\sb{c}} = X\ensuremath{\sb{c}} + I\ensuremath{\sb{c}}/C. (iii) Fit the additive model \ensuremath{\mu} + \ensuremath{\alpha}\ensuremath{\sb{c\ensuremath{'}}} + \ensuremath{\beta}\ensuremath{\sb{c}} to the off-diagonal \ensuremath{\delta} by least squares and compute \ensuremath{\hat{\gamma}} from its residuals (formula under \emph{The pair interaction and the bias of its estimate}, below). (iv) Report \ensuremath{\bar{X}} \ensuremath{\pm} t\ensuremath{\sb{C\ensuremath{-}1}}\ensuremath{\cdot}\ensuremath{\surd}({[}s\ensuremath{\sp{2}}(\ensuremath{\tilde{X}}) + L max(\ensuremath{\hat{\gamma}}, 0){]}/C + q-term), beside the usual and the Nadeau--Bengio interval, and the ratio L\ensuremath{\cdot}\ensuremath{\hat{\gamma}}/s\ensuremath{\sp{2}}(\ensuremath{\tilde{X}}) of the untruncated pair-interaction increment to the sample variance of the pseudo-values; it can exceed one, is not the fraction of the estimated variance due to the pair term, and is not a coverage diagnostic. (v) Report the jackknife interval with s\ensuremath{\sp{2}}(X + I) for the procedure-level target U. (vi) Apply the decision rule of Section 6.4; with C \textless{} 8 every interval is descriptive. C \ensuremath{\geq} 4 is needed so that every refit still has the two training contexts that the cross-validated comparators require.

\end{tcolorbox}

\emph{What is new and what is not.} Fold dependence and the impossibility of an unbiased variance for the procedure-level error from one run are known \citep{nadeau2003inference, bengio2004unbiased}, and the leave-two-out refits are those of the delete-2 jackknife \citep{efron1981jackknife}. The Nadeau--Bengio correction, \ensuremath{\surd}(1 + C/L) times the usual half-width, needs no refits and is our main comparison. New, to our knowledge, are the finite-C decomposition about the conditional target, the weight-1/C pseudo-values, and the pair-term estimate with its bias.

\emph{What this means for a user.} The variance estimate of the nested interval has a bias that can have either sign and that the data cannot identify (it comes from the pair-term estimate and, when a context's influence does not dilute, from the pseudo-values too), so it is not conservative in general (see the paragraph of that name, below). Neither weight on the pair term is preferable on theoretical grounds; L is this paper's retained choice, not a recommended weight. We therefore report the nested interval with the weight L beside the weight L \ensuremath{-} 1, and beside the usual and the Nadeau--Bengio intervals; where the pair term is influential we recommend reporting the sensitivity of the interval to the weight (\emph{Choice of the pair-term weight}, below). At four contexts the pair term is not estimable in any useful sense (\emph{At four contexts}, below), and with fewer than eight contexts every interval is descriptive (Section 6.4).

\subsubsection*{Theory of the Nested Interval}

\emph{Setting.} There are C contexts; fold c holds out context c and trains on the other L = C \ensuremath{-} 1. Let X\ensuremath{\sb{c}} be the per-fold statistic: \ensuremath{\hat{R}}*\ensuremath{\sb{c}}, or a contrast \ensuremath{\hat{\Delta}}\ensuremath{\sb{c}} with a comparator fixed in advance (condition (F) of Table 3: the fold statistic, comparator included, is fixed before any fold is scored), with every fitted quantity (reference, \ensuremath{\hat{Q}}, comparator, panel predictor) built from fold c's training contexts and side 1. Write Z\ensuremath{\sb{c}} for context c's truth and halves, and \ensuremath{\tilde{Z}}\ensuremath{\sb{c}} for Z\ensuremath{\sb{c}} together with the panels of fold c.~Under (B5) (training and new contexts are independent draws from one population) the Z\ensuremath{\sb{c}} are i.i.d., and X\ensuremath{\sb{c}} is a symmetric function of the L training contexts. The Hoeffding (analysis-of-variance) expansion \citep{hoeffding1948class, efron1981jackknife} writes

\[X_c=\bar\theta+a(\tilde Z_c)+\sum_{l\ne c}b(Z_l)+\sum_{l\ne c}h_{ab}(\tilde Z_c,Z_l)+\sum_{\{l,l'\}\not\ni c}h_{bb}(Z_l,Z_{l'})+\cdots,\]

with mutually orthogonal terms of mean zero in each argument. a is the \emph{test effect} of a context, b its \emph{training effect} on the other folds, and h\ensuremath{\sb{ab}}, h\ensuremath{\sb{bb}} pairwise interactions (test \ensuremath{\times} training and training \ensuremath{\times} training). Fold c's conditional target is its expectation given fold c's training set; subtracting it removes every term that does not involve \ensuremath{\tilde{Z}}\ensuremath{\sb{c}}. What is left, the error of X\ensuremath{\sb{c}} about its conditional target, is the held-out context's own effect plus its interactions with the training contexts: e\ensuremath{\sb{c}} = a(\ensuremath{\tilde{Z}}\ensuremath{\sb{c}}) + \ensuremath{\Sigma}\ensuremath{\sb{l}} h\ensuremath{\sb{ab}}(\ensuremath{\tilde{Z}}\ensuremath{\sb{c}}, Z\ensuremath{\sb{l}}) + \ensuremath{\cdots}. The expansion needs finite second moments, which a per-context ratio does not have (Section 6.1). For \ensuremath{\hat{R}}*\ensuremath{\sb{c}} and \ensuremath{\hat{\Delta}}\ensuremath{\sb{c}} the results below are therefore stated for the linearised fold statistic X\ensuremath{\sp{L}}\ensuremath{\sb{c}} = R*\ensuremath{\sb{c}} + \ensuremath{\lambda}\ensuremath{\sb{c}} (\ensuremath{\lambda}\ensuremath{\sb{c}} the linear error term of Section 6.5, fold by fold); X\ensuremath{\sb{c}} \ensuremath{-} X\ensuremath{\sp{L}}\ensuremath{\sb{c}} = o\ensuremath{\sb{p}}(\ensuremath{\lambda}\ensuremath{\sb{c}}) when every yardstick is precise, though not in refits where S \ensuremath{-} \ensuremath{\hat{Q}} approaches zero (Supplementary Section S2.11). The energy contrast A\ensuremath{\sb{c}} has finite moments, and the results apply to it directly.

Proposition 5 splits the variance of the fold mean into the variance of each fold's own error (its test effect and its interactions) and the covariance between folds that the shared training contexts create, and part (c) gives what the usual interval estimates instead, which is too small when the training main effect is strongly correlated with the test effect or when \ensuremath{\gamma} \textgreater{} 0. Below, the \emph{order} k of a term is its number of training arguments: a count of arguments, not a magnitude.

\begin{tcolorbox}[breakable,enhanced jigsaw,colback=white,colframe=black!45,boxrule=0.5pt,arc=0pt,left=5pt,right=5pt,top=4pt,bottom=4pt,fontupper=\small]
\setlength{\parindent}{0pt}\setlength{\parskip}{3pt}
\textbf{Proposition 5 (variance of the fold mean).} Assume (B5), (F) and a fold statistic with finite second moments (for ratios, X\ensuremath{\sp{L}}\ensuremath{\sb{c}}). Let \ensuremath{\sigma}\ensuremath{\sb{a}}\ensuremath{\sp{2}} = Var a, \ensuremath{\sigma}\ensuremath{\sp{2}}\ensuremath{\sb{ab,2}} = Var h\ensuremath{\sb{ab}} and \ensuremath{\gamma} = E{[}h\ensuremath{\sb{ab}}(\ensuremath{\tilde{Z}}, Z\ensuremath{'}) h\ensuremath{\sb{ab}}(\ensuremath{\tilde{Z}}\ensuremath{'}, Z){]}, the symmetric part of the test \ensuremath{\times} training interaction. (a) Exactly,

\[C\,\mathrm{Var}(\bar e)=\sum_{k=0}^{L}\binom{L}{k}\sigma^2_{a,k}+L\sum_{k=1}^{L}\binom{L-1}{k-1}\gamma_k ,\]

where \ensuremath{\sigma}\ensuremath{\sp{2}}\ensuremath{\sb{a,k}} and \ensuremath{\gamma}\ensuremath{\sb{k}} are the variance and the symmetric cross-moment of the Hoeffding terms of e\ensuremath{\sb{c}} of order k (\ensuremath{\sigma}\ensuremath{\sp{2}}\ensuremath{\sb{a,0}} = \ensuremath{\sigma}\ensuremath{\sb{a}}\ensuremath{\sp{2}}, \ensuremath{\sigma}\ensuremath{\sp{2}}\ensuremath{\sb{a,1}} = \ensuremath{\sigma}\ensuremath{\sp{2}}\ensuremath{\sb{ab,2}}, \ensuremath{\gamma}\ensuremath{\sb{1}} = \ensuremath{\gamma}). With the terms of order k \ensuremath{\leq} 1 only, C\ensuremath{\cdot}Var(\ensuremath{\bar{e}}) = \ensuremath{\sigma}\ensuremath{\sb{a}}\ensuremath{\sp{2}} + L(\ensuremath{\sigma}\ensuremath{\sp{2}}\ensuremath{\sb{ab,2}} + \ensuremath{\gamma}). (b) The training main effects b belong to the target: with the order-0 term alone, the variance of the fold mean about \ensuremath{\theta}\ensuremath{\sb{\mathrm{LOO}}} is \ensuremath{\sigma}\ensuremath{\sb{a}}\ensuremath{\sp{2}}/C, plus the q-term. All covariance between the errors of two folds comes from orders k \ensuremath{\geq} 1; its order-1 part is L\ensuremath{\gamma}/C in total. (c) The sample variance of the fold values has expectation Var(a \ensuremath{-} b) + L\ensuremath{\sigma}\ensuremath{\sp{2}}\ensuremath{\sb{ab,2}} \ensuremath{-} \ensuremath{\gamma} + (terms in h\ensuremath{\sb{bb}} and of order k \ensuremath{\geq} 2). With main effects only, the usual interval estimates Var(a \ensuremath{-} b)/C, which is too small when Corr(a, b) \textgreater{} \ensuremath{\sigma}\ensuremath{\sb{b}}/(2\ensuremath{\sigma}\ensuremath{\sb{a}}); with the order-1 terms it also carries \ensuremath{-}\ensuremath{\gamma} where C\ensuremath{\cdot}Var(\ensuremath{\bar{e}}) needs L\ensuremath{\gamma}, a gap of (L + 1)\ensuremath{\gamma}. (d) \emph{The small parameter.} If the fold statistic depends on the training set through averages, a term of order k is O(L\ensuremath{\sp{\ensuremath{-}k}}), each summand of (a) with index k is O(L\ensuremath{\sp{\ensuremath{-}k}}) relative to \ensuremath{\sigma}\ensuremath{\sb{a}}\ensuremath{\sp{2}}, and (a) is an expansion in 1/L. At C = 4, 1/L = 1/3 is not small, and no truncation of (a) is justified by order: in our simulator the covariance between folds was 40\% of the needed variance there, for a contrast with a selected comparator (Section 7.5).

\end{tcolorbox}

Proposition 6 adds to each fold value 1/C of its context's influence sum (how much adding that context changes the other folds). Under (H1) (the fold statistic is additive in the held-out context and each training context, and removing a training context rescales the others' effects by L/(L \ensuremath{-} 1); exact when the reference enters linearly and does not interact with the held-out context; approximate for ratios, fitted shrinkage and panel predictors, Table 3), the sample variance of these pseudo-values is unbiased for the held-out contexts' own variance \ensuremath{\sigma}\ensuremath{\sb{a}}\ensuremath{\sp{2}}. Under (H2) (one context's total training influence does not depend on L) it estimates \ensuremath{\sigma}\ensuremath{\sb{a}}\ensuremath{\sp{2}} only under a further stability assumption, without a rate.

\begin{tcolorbox}[breakable,enhanced jigsaw,colback=white,colframe=black!45,boxrule=0.5pt,arc=0pt,left=5pt,right=5pt,top=4pt,bottom=4pt,fontupper=\small]
\setlength{\parindent}{0pt}\setlength{\parskip}{3pt}
\textbf{Proposition 6 (influence-corrected pseudo-values).} Assume (F). For c \ensuremath{\neq} c\ensuremath{'} let X\ensuremath{\sb{c\ensuremath{'}}}\ensuremath{\sp{(\ensuremath{-}c)}} be fold c\ensuremath{'} re-scored on the same panels with context c also removed from its training set, \ensuremath{\delta}\ensuremath{\sb{c\ensuremath{'}c}} = X\ensuremath{\sb{c\ensuremath{'}}} \ensuremath{-} X\ensuremath{\sb{c\ensuremath{'}}}\ensuremath{\sp{(\ensuremath{-}c)}} the change that adding context c makes to fold c\ensuremath{'}, and I\ensuremath{\sb{c}} = \ensuremath{\Sigma}\ensuremath{\sb{c\ensuremath{'}\ensuremath{\neq}c}} \ensuremath{\delta}\ensuremath{\sb{c\ensuremath{'}c}} the \emph{influence sum} of context c.~Define \ensuremath{\tilde{X}}\ensuremath{\sb{c}} = X\ensuremath{\sb{c}} + I\ensuremath{\sb{c}}/C. (a) Under (H1), \ensuremath{\tilde{X}}\ensuremath{\sb{c}} = a(\ensuremath{\tilde{Z}}\ensuremath{\sb{c}}) plus a random term common to all c, exactly. Hence E s\ensuremath{\sp{2}}(\ensuremath{\tilde{X}}) = \ensuremath{\sigma}\ensuremath{\sb{a}}\ensuremath{\sp{2}}, and if a is Gaussian, (\ensuremath{\bar{X}} \ensuremath{-} \ensuremath{\theta}\ensuremath{\sp{H}})/\ensuremath{\surd}(s\ensuremath{\sp{2}}(\ensuremath{\tilde{X}})/C) \ensuremath{\sim} t\ensuremath{\sb{C\ensuremath{-}1}} exactly, where \ensuremath{\theta}\ensuremath{\sp{H}} = C\ensuremath{\sp{-1}}\ensuremath{\Sigma}\ensuremath{\sb{c}} E{[}X\ensuremath{\sb{c}} \textbar{} training set of fold c{]} is the mean of the folds' conditional expectations; it equals \ensuremath{\theta}\ensuremath{\sb{\mathrm{LOO}}} plus the mean over folds of the conditional bias from the error of \ensuremath{\hat{Q}} (the q-bias). This is the influence-corrected pivot; under (H1) the pair term below is zero. (b) For a general fold statistic, under (H2), the single-context part of \ensuremath{\tilde{X}}\ensuremath{\sb{c}} that varies with c is a\ensuremath{\sb{L}} \ensuremath{-} C\ensuremath{\sp{-1}}(a\ensuremath{\sb{L}} \ensuremath{-} a\ensuremath{\sb{L\ensuremath{-}1}}) evaluated at \ensuremath{\tilde{Z}}\ensuremath{\sb{c}}. So s\ensuremath{\sp{2}}(\ensuremath{\tilde{X}}) estimates \ensuremath{\sigma}\ensuremath{\sb{a}}\ensuremath{\sp{2}} only under the further assumption that the test effect changes little with one more training context and that the interaction terms are small (stability): an assumption without a rate, not a result. (c) With weight 1 instead of 1/C, X\ensuremath{\sb{c}} + I\ensuremath{\sb{c}} is the jackknife pseudo-value \citep{efron1981jackknife} and s\ensuremath{\sp{2}}(X + I)/C is the delete-one jackknife variance of \ensuremath{\bar{X}}, which estimates the variance about the procedure-level target U; weight 0 gives the usual interval.

\end{tcolorbox}

\emph{The pair interaction and the bias of its estimate.} Under (H1) the pseudo-values are exact. Otherwise, to pairwise order, what they leave is mainly the pair interaction \ensuremath{\gamma} of Proposition 5 (zero under (H1)), and, when a context's influence does not dilute with L, part of the training main effect b. \ensuremath{\gamma} is estimated from the matrix of add-one differences, and the estimate has a bias of either sign (what this means for a user is summarised after Algorithm 1). Arrange the add-one differences \ensuremath{\delta}\ensuremath{\sb{c\ensuremath{'}c}} in a C \ensuremath{\times} C matrix with an empty diagonal. Under (H1) it is additive, \ensuremath{\delta}\ensuremath{\sb{c\ensuremath{'}c}} = \ensuremath{\mu} + \ensuremath{\alpha}\ensuremath{\sb{c\ensuremath{'}}} + \ensuremath{\beta}\ensuremath{\sb{c}}. Fit this two-way model by least squares on the C(C \ensuremath{-} 1) off-diagonal cells and call the residuals r\ensuremath{\sb{c\ensuremath{'}c}}; each pair of mirror cells splits into a symmetric and an antisymmetric part (degrees of freedom: Supplementary Section S9.4). Then

\[\hat\gamma=\frac{2}{C(C-1)}\sum_{c<c'}r_{c'c}\,r_{cc'},\qquad
\widehat{\mathrm{SE}}^2=\frac{s^2(\tilde X)+L\max(\hat\gamma,0)}{C}+\text{q-term},\qquad \bar X\pm t_{C-1,0.975}\,\widehat{\mathrm{SE}} .\]

The centre stays \ensuremath{\bar{X}}; the pseudo-values are used for the variance only. For the pairwise terms (those with at most two contexts as arguments) a cell carries the interactions of the \emph{refit}, which has L \ensuremath{-} 1 training contexts (primes mark this level): \ensuremath{\gamma}\ensuremath{'} and \ensuremath{\sigma}\ensuremath{'}\ensuremath{\sp{2}}\ensuremath{\sb{ab}}, the symmetric cross-moment and variance of h\ensuremath{'}\ensuremath{\sb{ab}}; \ensuremath{\sigma}\ensuremath{'}\ensuremath{\sp{2}}\ensuremath{\sb{bb}}, the variance of h\ensuremath{'}\ensuremath{\sb{bb}}; and \ensuremath{\rho}\ensuremath{'} = E{[}h\ensuremath{'}\ensuremath{\sb{ab}} h\ensuremath{'}\ensuremath{\sb{bb}}{]}. Under (B5) the expectation of \ensuremath{\hat{\gamma}} is, exactly for the pairwise terms, a combination of \ensuremath{\gamma}\ensuremath{'}, \ensuremath{\sigma}\ensuremath{'}\ensuremath{\sp{2}}\ensuremath{\sb{ab}}, \ensuremath{\sigma}\ensuremath{'}\ensuremath{\sp{2}}\ensuremath{\sb{bb}} and \ensuremath{\rho}\ensuremath{'}, so \ensuremath{\hat{\gamma}} has a bias of either sign (formula and special cases: Supplementary Section S9.4).

Corollary 1 says that the residuals carry too little information to remove this bias.

\begin{tcolorbox}[breakable,enhanced jigsaw,colback=white,colframe=black!45,boxrule=0.5pt,arc=0pt,left=5pt,right=5pt,top=4pt,bottom=4pt,fontupper=\small]
\setlength{\parindent}{0pt}\setlength{\parskip}{3pt}
\textbf{Corollary 1 (identification).} Under (B5), for the pairwise terms, the residuals carry two second moments, the expectations (\ensuremath{\sigma}\ensuremath{'}\ensuremath{\sp{2}}\ensuremath{\sb{ab}} + \ensuremath{\gamma}\ensuremath{'})/2 + \ensuremath{\sigma}\ensuremath{'}\ensuremath{\sp{2}}\ensuremath{\sb{bb}} \ensuremath{-} 2\ensuremath{\rho}\ensuremath{'} and (\ensuremath{\sigma}\ensuremath{'}\ensuremath{\sp{2}}\ensuremath{\sb{ab}} \ensuremath{-} \ensuremath{\gamma}\ensuremath{'})/2 of their symmetric and antisymmetric mean squares MS\ensuremath{\sb{\mathrm{sym}}} and MS\ensuremath{\sb{\mathrm{anti}}}, in three unknowns. So no quadratic form in them is unbiased for \ensuremath{\gamma}\ensuremath{'} for every distribution, nor for the fold-level \ensuremath{\gamma} without an assumption on \ensuremath{\gamma}\ensuremath{'}/\ensuremath{\gamma}, which a second level of refits (two contexts removed) would identify (Supplementary Section S2.11).

\end{tcolorbox}

\emph{The variance estimate is not conservative in general.} s\ensuremath{\sp{2}}(\ensuremath{\tilde{X}}) already contains about one \ensuremath{\gamma}. Before truncation the excess of E{[}s\ensuremath{\sp{2}}(\ensuremath{\tilde{X}}) + L\ensuremath{\hat{\gamma}}{]} over C\ensuremath{\cdot}Var(\ensuremath{\bar{e}}) can have either sign (pairwise terms, proved for every C \ensuremath{\geq} 4): at C = 4, when training acts through averages, it is negative when \ensuremath{\gamma} \textless{} 0.2\ensuremath{\sigma}\ensuremath{\sp{2}}\ensuremath{\sb{ab,2}} or when a positive \ensuremath{\rho} = E{[}h\ensuremath{\sb{ab}} h\ensuremath{\sb{bb}}{]} dominates; and if a context's influence does not dilute with L the pseudo-values do not remove the training main effect b, and a negative Cov(a, b) can make the excess positive even when \ensuremath{\gamma} \ensuremath{\geq} 0. The data cannot identify which case holds, and only the truncation at zero keeps the estimate from falling below s\ensuremath{\sp{2}}(\ensuremath{\tilde{X}}). In our simulator, where s\ensuremath{\sp{2}}(\ensuremath{\tilde{X}}) + L\ensuremath{\hat{\gamma}} averaged 1.44, 1.18 and 1.03 times C\ensuremath{\cdot}Var(\ensuremath{\bar{e}}) at C = 4, 7, 10, the pairwise terms did not account for the expectation of the variance estimate at four or seven contexts (empirical diagnostics of ratios that need not have moments; coefficients and details: Supplementary Section S9.4).

\emph{Choice of the pair-term weight.} Our analyses use the weight L because it was the rule in place before this bias was derived, and we did not change it after seeing coverages: it is this paper's retained implementation choice, not a generally recommended weight. The bias of each weight depends on a scaling and on moments, main effects included when influence does not dilute, that the data do not identify. The weight L \ensuremath{-} 1 is unbiased for the pairwise terms when the statistic is known to depend on the training set only through averages, without training \ensuremath{\times} training terms. The Nadeau--Bengio interval serves as a simple benchmark for the sensitivity to the weight (\emph{What this means for a user}, above). In simulation and on real subsets of cell lines the two weights gave close intervals (Sections 7.5 and 8.6). We also report a degrees-of-freedom-corrected version with MS\ensuremath{\sb{\mathrm{sym}}} \ensuremath{-} MS\ensuremath{\sb{\mathrm{anti}}} in place of \ensuremath{\hat{\gamma}} (2.25 times \ensuremath{\gamma} at C = 4 under averaging) (Section 7.5). We call the interval with s\ensuremath{\sp{2}}(\ensuremath{\tilde{X}}) + L max(\ensuremath{\hat{\gamma}}, 0) the \emph{nested interval}.

\emph{At four contexts.} The symmetric residuals are equal on complementary pairs and sum to zero over the three pairings, so the pair term rests on two effective degrees of freedom and is not estimable in any useful sense; we treat every interval there as descriptive (Section 6.4). \emph{Scale.} The ratio L\ensuremath{\cdot}\ensuremath{\hat{\gamma}}/s\ensuremath{\sp{2}}(\ensuremath{\tilde{X}}) is not scale-invariant: multiplying row c\ensuremath{'} of the matrix by B\ensuremath{\sb{c\ensuremath{'}}}, as the energy scale does, turns an additive column effect \ensuremath{\beta}\ensuremath{\sb{c}} into the interaction (B\ensuremath{\sb{c\ensuremath{'}}} \ensuremath{-} \ensuremath{\bar{B}})(\ensuremath{\beta}\ensuremath{\sb{c}} \ensuremath{-} \ensuremath{\bar{\beta}}), so \ensuremath{\hat{\gamma}} and the ratio can differ by an order of magnitude between the R\ensuremath{\sp{\circ}}* and energy scales (Section 8.3).

\subsection{Decision Scale, Ratio of Means and the Fieller Set}

This subsection fixes what is reported and how a decision is made: the decision quantity and its scale, a check that needs neither \ensuremath{\hat{q}} nor a ratio, the ratio-of-means alternative with its Fieller set, and the decision rule.

\emph{The decision scale.} The decision quantity is the mean over contexts, with equal weights, of the per-context contrast on the R* scale, \ensuremath{\hat{\Delta}}\ensuremath{\sb{c}} = \ensuremath{\Sigma}\ensuremath{\sb{j}}{[}N\ensuremath{\sb{cj}}(\ensuremath{\hat{y}}) \ensuremath{-} N\ensuremath{\sb{cj}}(\ensuremath{\hat{y}}\ensuremath{\sb{0}}){]}/B\ensuremath{\sb{c}}. In each context its sign is that of the q-free R-scale contrast and of the energy contrast A\ensuremath{\sb{c}} = \ensuremath{\Sigma}\ensuremath{\sb{j}}{[}N\ensuremath{\sb{cj}}(\ensuremath{\hat{y}}) \ensuremath{-} N\ensuremath{\sb{cj}}(\ensuremath{\hat{y}}\ensuremath{\sb{0}}){]}, because all three share the numerator and have positive denominators; the means over contexts can differ in sign only when the per-context contrasts have mixed signs. Equal weights on the R* scale make each context count once. As a check that needs neither \ensuremath{\hat{q}} nor a ratio we report the \emph{energy contrast} \ensuremath{\bar{A}}, the mean of A\ensuremath{\sb{c}}, with its t-interval (nested under leave-one-context-out), the split-sample analogue of the loss differential of \citet{diebold1995comparing}: unbiased averaged over the training noise, with finite moments; ratio-free and q-free but not scale-free. In every primary analysis below it agreed in sign with the R and R* contrasts wherever any of the three was clearly non-zero (Supplementary Sections S5.10 and S7).

\emph{Ratio of means and the Fieller set.} The ratio-of-means target is \ensuremath{\theta}\ensuremath{\sb{\mathrm{ROM}}} = E(\ensuremath{\|}D*\ensuremath{\sb{c}}\ensuremath{\|}\ensuremath{\sp{2}} \ensuremath{-} W\ensuremath{\sb{c}})/E\ensuremath{\|}D*\ensuremath{\sb{c}}\ensuremath{\|}\ensuremath{\sp{2}}, with the expectations over contexts and over the training noise (a marginal target, not the conditional target II; Supplementary Section S2.10). With A\ensuremath{\sb{c}}, B\ensuremath{\sb{c}} the panel sums of Table 1, \ensuremath{\bar{A}} and \ensuremath{\bar{B}} their means, and s\ensuremath{\sb{AA}}, s\ensuremath{\sb{BB}}, s\ensuremath{\sb{AB}} their sample (co)variances divided by C, the q-term enters in absolute units as v = {[}C(C \ensuremath{-} 1){]}\ensuremath{\sp{-1}} \ensuremath{\Sigma}\ensuremath{\sb{c\ensuremath{\neq}c\ensuremath{'}}} \ensuremath{\hat{Q}}\ensuremath{\sb{c}}\ensuremath{\hat{Q}}\ensuremath{\sb{c\ensuremath{'}}} \ensuremath{\hat{\Sigma}}\ensuremath{\sb{q,cc\ensuremath{'}}}, multiplying (1 \ensuremath{-} \ensuremath{\theta})\ensuremath{\sp{2}} for a single predictor and \ensuremath{\theta}\ensuremath{\sp{2}} for a contrast; we truncate v at zero, which keeps the variance function non-negative (v was positive in the four-line and fMRI analyses). An approximation to Fieller's set for the ratio of means \citep{fieller1954some} (a confidence set for a ratio, which can be unbounded when the denominator may be near zero) is

\[\{\theta:\ (\bar A-\theta\bar B)^2\le t^2_{C-1}\,[s_{AA}-2\theta s_{AB}+\theta^2 s_{BB}+v\,w(\theta)]\},\qquad w(\theta)=(1-\theta)^2\ \text{or}\ \theta^2 .\]

It is bounded exactly when g\ensuremath{\sb{F}} = t\ensuremath{\sp{2}}(s\ensuremath{\sb{BB}} + v)/\ensuremath{\bar{B}}\ensuremath{\sp{2}} \textless{} 1, that is, when the data bound the mean yardstick away from zero; no confidence set for a ratio can guarantee both coverage and bounded length when its denominator can be near zero \citep{gleser1987nonexistence, dufour1997some}. The coverage of this approximation is not proved. On the real data g\ensuremath{\sb{F}} was 0.11--0.22 for the item-specific part (Supplementary Section S2.10). Under leave-one-context-out the Fieller set carries no pair term and is descriptive.

\emph{Decision rule.} A contrast is \emph{resolved in favour of the predictor} only if all four conditions hold:

\begin{enumerate}
\tightlist
\item
  \emph{Exchangeable contexts.} The rule applies to contexts that can be treated as exchangeable draws from one population (B5); with contexts from several studies no contrast is called resolved.
\item
  \emph{Pre-specification.} Before any fold is scored, the comparators, the scale (R\ensuremath{\sp{\circ}}*), the panel size and the level are named.
\item
  \emph{At least eight contexts.} With fewer than eight contexts no contrast is called resolved, whatever its interval shows, and the interval is reported as a description.
\item
  \emph{Every comparator.} The lower end of the two-sided 95\% interval (the nested interval under leave-one-context-out) is above zero for every pre-specified comparator.
\end{enumerate}

Requiring all comparators is an intersection--union rule: a favourable conclusion needs every comparison to succeed, so its error rate is no larger than the largest error rate of the individual comparisons, and no multiplicity adjustment over comparators is made \citep{berger1982multiparameter}; each component has nominal one-sided error 2.5\%. In simulation with ten exchangeable contexts the rate at which the target lay below the nested interval, the error that matters for a conclusion in favour, was 0.033 for both pre-specified contrasts (Nadeau--Bengio 0.022 and 0.025), and 0.037 on real subsets of eight lines (Section 8.6). Several claims (panel sizes, predictors) are a family and need an adjustment over it, as in Section 9.2, where we use Holm's step-down familywise adjustment \citep{holm1979simple}. The threshold of eight is a convention, not a derived boundary, and nothing shows inference becoming calibrated at eight contexts: it was fixed with the rule, after the applications were known (eight is the number of fMRI subjects, Section 9.2). What supports a threshold of this kind is that at C = 4 the pair term rests on 2 + 3 residual degrees of freedom and the simulated coverage of the nested interval ranged from 0.92 to 1.00 across settings, against 0.95--0.97 at C = 7 and 10 for the pre-specified contrasts with exchangeable contexts (Section 7.5); C = 5 and 6 were not simulated, and C = 8 only in the fMRI-like setting (Section 7.6). Contrasts with a comparator chosen on the same folds, other scales and secondary panel sizes are descriptive. In an exact null in which fold errors are uncorrelated by construction (Section 7.5) the nested interval excluded zero in 2.5--3.7\% of data sets; with correlated fold errors, simulated only in a model with known components, in 2.4--4.5\%. These are empirical null rejection rates, not a proof of size control.

\subsection{First-Order Coverage of the Context t-Interval Under Gaussian Context Effects}

Proposition 7 shows that, with one shared training set and Gaussian context effects, the context t-interval of Section 6.2 keeps at least its nominal coverage of target II (over new contexts and training noise) in the limit as every yardstick becomes precise: whatever the q-term if the common error is negligible (part (a)), and, under further conditions, if the q-term is at least the variance of the common error (part (b)). Part (c) states which q-terms are large enough.

\begin{tcolorbox}[breakable,enhanced jigsaw,colback=white,colframe=black!45,boxrule=0.5pt,arc=0pt,left=5pt,right=5pt,top=4pt,bottom=4pt,fontupper=\small]
\setlength{\parindent}{0pt}\setlength{\parskip}{3pt}
\textbf{Proposition 7 (first-order coverage under Gaussian context effects).} Let C \ensuremath{\geq} 2 new contexts share one training set T, with C, J and L fixed, and let X\ensuremath{\sb{c}} be \ensuremath{\hat{R}}*\ensuremath{\sb{c}} or a contrast \ensuremath{\hat{\Delta}}\ensuremath{\sb{c}}, with B*\ensuremath{\sb{c}} = \ensuremath{\Sigma}\ensuremath{\sb{j}}\ensuremath{\|}D*\ensuremath{\sb{cj}}\ensuremath{\|}\ensuremath{\sp{2}}. Assume (A0)--(A4), (B1) and (B4), and let the number of scored items per panel grow (a triangular array: the item set, and with it target II, changes with n\ensuremath{\sb{\ensuremath{\Pi}}}). Write X\ensuremath{\sp{L}}\ensuremath{\sb{c}} = R*\ensuremath{\sb{c}} + \ensuremath{\lambda}\ensuremath{\sb{c}} for the linearised per-context value, \ensuremath{\lambda}\ensuremath{\sb{c}} being the part of \ensuremath{\hat{R}}*\ensuremath{\sb{c}} \ensuremath{-} R*\ensuremath{\sb{c}} linear in the side-noise errors of N and S and in the error of \ensuremath{\hat{Q}} (Supplementary Section S2.12), b\ensuremath{\sb{T}} = E{[}\ensuremath{\lambda}\ensuremath{\sb{c}} \textbar{} T{]} for the bias common to all contexts (the effect on X of the error of \ensuremath{\hat{Q}} that they share) and \ensuremath{\sigma}\ensuremath{\sp{2}}\ensuremath{\sb{T}} = Var(X\ensuremath{\sp{L}}\ensuremath{\sb{c}} \textbar{} T). Suppose that (i) every yardstick becomes precise: (B\ensuremath{\sb{c}} \ensuremath{-} B*\ensuremath{\sb{c}})/B*\ensuremath{\sb{c}} \ensuremath{\rightarrow} 0 in probability (for isotropic side noise, when n\ensuremath{\sb{\ensuremath{\Pi}}}\ensuremath{\tau}\ensuremath{\sb{c}} \ensuremath{\rightarrow} \ensuremath{\infty}, q\ensuremath{\sb{c}} stays bounded away from one and n\ensuremath{\sb{\mathrm{eff}}} \ensuremath{\rightarrow} \ensuremath{\infty}); (ii) given T, the X\ensuremath{\sp{L}}\ensuremath{\sb{c}} are Gaussian, exactly or in the limit (their conditional law given T converging in probability); (iii) Var(\ensuremath{\lambda}\ensuremath{\sb{c}} \textbar{} T) = O\ensuremath{\sb{p}}(\ensuremath{\sigma}\ensuremath{\sp{2}}\ensuremath{\sb{T}}). Let \ensuremath{\hat{v}} \ensuremath{\geq} 0 be the q-term and SE\ensuremath{\sp{2}} = s\ensuremath{\sp{2}}\ensuremath{\sb{X}}/C + \ensuremath{\hat{v}}. (a) \emph{Negligible common error.} If b\ensuremath{\sb{T}}/\ensuremath{\sigma}\ensuremath{\sb{T}} \ensuremath{\rightarrow} 0 in probability, the interval \ensuremath{\bar{X}} \ensuremath{\pm} t\ensuremath{\sb{C\ensuremath{-}1,1\ensuremath{-}\ensuremath{\alpha}/2}}\ensuremath{\cdot}SE covers target II, E{[}R*\ensuremath{\sb{c}} \textbar{} T{]} (or its contrast), with a probability over new contexts and training noise whose limit inferior is at least 1 \ensuremath{-} \ensuremath{\alpha}, whatever the non-negative q-term; the limit is 1 \ensuremath{-} \ensuremath{\alpha} if \ensuremath{\hat{v}}/\ensuremath{\sigma}\ensuremath{\sp{2}}\ensuremath{\sb{T}} \ensuremath{\rightarrow} 0 in probability. (b) \emph{Material common error.} Suppose instead that, for deterministic \ensuremath{\sigma}\ensuremath{\sp{2}}\ensuremath{\sb{n}} and v\ensuremath{\sb{n}}, \ensuremath{\sigma}\ensuremath{\sp{2}}\ensuremath{\sb{T}}/\ensuremath{\sigma}\ensuremath{\sp{2}}\ensuremath{\sb{n}} \ensuremath{\rightarrow} 1 in probability (which requires nearly equal weights w\ensuremath{\sb{c}} across contexts; Supplementary Section S2.12) and b\ensuremath{\sb{T}}/\ensuremath{\surd}v\ensuremath{\sb{n}} is asymptotically standard normal over the training noise, and that (iv) the q-term is adequate: \ensuremath{\hat{v}} \ensuremath{\geq} v\ensuremath{\sb{n}}(1 + o\ensuremath{\sb{p}}(1)). Then the limit inferior of the coverage is again at least 1 \ensuremath{-} \ensuremath{\alpha}. (c) \emph{Which q-terms satisfy (iv).} With one common scored set, b\ensuremath{\sb{T}} = \ensuremath{\bar{w}}\ensuremath{\langle}\ensuremath{\varepsilon}\ensuremath{\sb{A}}, \ensuremath{\varepsilon}\ensuremath{\sb{B}}\ensuremath{\rangle} \ensuremath{-} \ensuremath{\langle}g, \ensuremath{\varepsilon}\ensuremath{\sb{A}} + \ensuremath{\varepsilon}\ensuremath{\sb{B}}\ensuremath{\rangle} with w\ensuremath{\sb{c}} = (1 \ensuremath{-} R*\ensuremath{\sb{c}})/B*\ensuremath{\sb{c}} (for a contrast, \ensuremath{-}\ensuremath{\Delta}*\ensuremath{\sb{c}}/B*\ensuremath{\sb{c}}), \ensuremath{\bar{w}} = E{[}w\ensuremath{\sb{c}} \textbar{} T{]} and g = E{[}w\ensuremath{\sb{c}}D*\ensuremath{\sb{c}} \textbar{} T{]}. Assume further that \ensuremath{\bar{w}} and g, which depend on the training noise through R*\ensuremath{\sb{c}}, may be replaced by non-random quantities at a cost o\ensuremath{\sb{p}}(\ensuremath{\surd}v\ensuremath{\sb{n}}); then v\ensuremath{\sb{n}} = \ensuremath{\bar{w}}\ensuremath{\sp{2}}tr(\ensuremath{\Sigma}\ensuremath{\sb{A}}\ensuremath{\Sigma}\ensuremath{\sb{B}}) + g\ensuremath{\sp{\mathsf{T}}}(\ensuremath{\Sigma}\ensuremath{\sb{A}} + \ensuremath{\Sigma}\ensuremath{\sb{B}})g, a first-order formula. The plug-in q-term of Section 6.2 satisfies (iv) if the weights are homogeneous and estimable (\ensuremath{\hat{w}}\ensuremath{\sb{c}}/\ensuremath{\bar{w}} \ensuremath{\rightarrow} 1 in probability), the trace part dominates, (B3) holds, the split noise is independent across items with no dominant item and bounded kurtosis, \ensuremath{\hat{T}}\ensuremath{\sb{U}} is in its per-item form, and \ensuremath{\hat{D}} is not materially negative (assumed, not proved). Conditions for a conditional q-term are in Supplementary Section S2.12.

\end{tcolorbox}

\emph{Why} (Supplementary Section S2.12). Given T the X\ensuremath{\sp{L}}\ensuremath{\sb{c}} are i.i.d. with mean target II plus b\ensuremath{\sb{T}}. A q-term can only enlarge the denominator of the t\ensuremath{\sb{C\ensuremath{-}1}} pivot, and a Gaussian b\ensuremath{\sb{T}} in its numerator, with at least its variance added to the squared denominator, can only raise coverage, because P(\textbar Z\textbar{} \ensuremath{\leq} c\ensuremath{\surd}x) is concave in x.

\emph{What is assumed and what is not proved.} Condition (ii) is the normality assumption of any t-interval over C units; with C = 4 it cannot be checked. Condition (iv) is proved for the plug-in only under part (c), \emph{not} when the \ensuremath{\Delta} part of V\ensuremath{\sb{q}} is material (45--88\% of \ensuremath{\hat{V}}\ensuremath{\sb{q}} in grid G3), the weights differ materially, (B3) fails, or for the full-array form, so coverage of the plug-in interval rests on simulation (Table 4). Proposition 7 covers neither coverage given the training data, nor finite n\ensuremath{\sb{\ensuremath{\Pi}}}, nor the leave-one-out intervals of Sections 8--9, nor study structure (Supplementary Section S2.12).

\section{Simulation With a Known Truth}

\subsection{Design}

We follow the ADEMP structure (aims, data-generating mechanisms, estimands, methods, performance measures) of \citet{morris2019simulation}; Supplementary Section S4.1 gives formulas and seeds.

\emph{Aims.} To measure the reference-side gap that target-side corrections leave (Section 7.2) and the estimators' bias (7.3), and to check coverage with shared training data, also given the training data and after flagging (7.4), and under leave-one-context-out, with exchangeable and with study-clustered contexts (7.5--7.6).

\emph{Data-generating mechanism.} In words, each context's response is the shared base effect, rescaled and shifted, plus random patterns, and the noise variance of each half scales as 1/(cells per half). A world has n = 60 items, G = 200 features and L training contexts. Training and new contexts come from the same law, so m*, D* and q are known; \ensuremath{\sigma}\ensuremath{\sb{s}}, the \emph{signal} multiplier, scales everything that differs between contexts. The default noise has a per-item cell-count factor, a component shared by the features of an item and a control-mean error; a \emph{Gaussian} and a \emph{heavy-tailed} (t\ensuremath{\sb{3}}) law and a \emph{replicate-component} variant are also used. The grids cover gap and bias (G1--G2), the q-term (G3), coverage with shared training (G4, G4c), leave-one-out (G5), the nested interval at C = 4, 7, 10 (G6), G6 with contexts grouped into studies (G7), and G6 at genome scale and in an fMRI-like setting (G8) (formula, noise laws and grid settings: Supplementary Section S9.5).

Section 7.5 adds a clustered C = 10 (studies of 4 + 3 + 3), an \emph{exact null} and the pairwise model with known components (Supplementary Section S4.14).

\emph{Methods.} Predictors: m; \ensuremath{\lambda}\ensuremath{\cdot}m with the plain least-squares panel factor (the application shrinks and clips it); a shift-only estimator; a PACT-like predictor (named after PACT, the author's panel predictor used in Section 8), the panel mean plus a ridge mixture of the training contexts' item-centred responses with weights fitted on the panel (penalty: Supplementary Section S9.5); an empirical-Bayes shrunk mean; and the four training-only rules, including the rule \emph{selected} as best on the same data.

\emph{Performance measures.} Median and 5\%-trimmed errors with bootstrap Monte Carlo SEs (the simulation's own sampling error; a per-context ratio need not have a mean), the error of the ratio of expectations, and coverage (Monte Carlo SE about 0.005 near 0.95 and 0.008 near 0.85). Every cell run is reported; none was tried and discarded.

\subsection{What Target-Side Corrections Measure When the Baseline Is Noisy}

On the item-specific part we compared \ensuremath{\hat{R}}\ensuremath{\sp{\circ}}* with three target-side approaches, in our implementations (Supplementary Section S4.3): the split-sample \ensuremath{\hat{R}}\ensuremath{\sp{\circ}}; a noise-corrected explained variance of the residual from m \citep{pospisil2021unbiased}; and a calibration between the mean baseline and a split-half duplicate ceiling \citep{vollenweider2026signal}. For each we report the \emph{reference-side gap}, its expectation with the measured baseline minus that with the noise-free baseline: for the target-side methods a difference between estimands, not an error. The first two agreed within 0.03 and their gap tracked q\ensuremath{\sp{\circ}}(1 \ensuremath{-} R\ensuremath{\sp{\circ}}*) (correlation 0.998; 0.11 for the PACT-like predictor in the base setting); the third's gap changed sign across settings (Supplementary Table S8). \ensuremath{\hat{R}}\ensuremath{\sp{\circ}}* had a gap within 0.021 of zero in every unflagged cell with q\ensuremath{\sp{\circ}} \ensuremath{\leq} 0.33; correlation-based scores behaved alike (Supplementary Section S3).

\subsection{Bias of the Estimators}

Marginally over the training noise, both \ensuremath{\hat{Q}} forms were unbiased for Q and for Q\ensuremath{\sb{\mathrm{eff}}} (neither is unbiased for the realised Q\ensuremath{\sb{\mathrm{eff}}} given the training data; Section 5). In grid G2 the ratio of expectations was within Monte Carlo error of its truth in every cell with true q\ensuremath{\sp{\circ}} \ensuremath{\leq} 0.4 and cell-mean CV(S\ensuremath{\sp{\circ}}) \ensuremath{\leq} 0.3, and the median error of the per-context \ensuremath{\hat{R}}\ensuremath{\sp{\circ}}* was at most 0.034 there; it failed only at low signal with few cells, through the side noise (Supplementary Tables S6--S7).

\subsection{Coverage With Shared Training Data}

\emph{The q-term.} Across grid G3 the variance needed for the common error of \ensuremath{\hat{Q}}, divided by what a fixed factor of 2 supplied, ranged from 0.005 to 62; for the plug-in \ensuremath{\hat{V}}\ensuremath{\sb{q}} it ranged from 0.88 to 1.49 (Supplementary Table S10).

\emph{Coverage} (Table 4). With three contexts every interval with a q-term covered 0.948--0.977; with eight, the plug-in covered 0.935--0.953 for m, whose R\ensuremath{\sp{\circ}}* is almost all reference noise, 0.952--0.961 for the PACT-like predictor and 0.942--0.951 for contrasts. m's interval falls short for two reasons: \ensuremath{\hat{V}}\ensuremath{\sb{q}} under-states V\ensuremath{\sb{q}} when training contexts differ in noise (with the exact V\ensuremath{\sb{q}}, coverage 0.948--0.956), and its ratio is right-skewed (with the oracle Q, 0.931).

\begingroup\small\setlength{\tabcolsep}{3.0pt}
\renewcommand{\arraystretch}{1.0}
\setlength{\LTpre}{8pt}\setlength{\LTpost}{6pt}
\begin{longtable}{@{}>{\raggedright\arraybackslash}p{141.3pt}>{\raggedright\arraybackslash}p{15.2pt}>{\raggedright\arraybackslash}p{43.6pt}>{\raggedright\arraybackslash}p{76.1pt}>{\raggedright\arraybackslash}p{51.8pt}>{\raggedright\arraybackslash}p{76.1pt}@{}}
\multicolumn{6}{@{}p{434.0pt}@{}}{\small\textbf{Table~4.}~Coverage of the 95\% context t-interval for R\ensuremath{\sp{\circ}}*, shared training data. (a) Three contexts: grid G4, 2,000 experiments, target from 60 contexts (median width in brackets). (b) Eight contexts: design G4c, 12,000 experiments, target from 312 contexts (Monte Carlo SE, clustered by training set, 0.002--0.007, and up to 0.010 with \ensuremath{\hat{q}} fixed). (c) Coverage given the training data (decile 1: \ensuremath{\hat{Q}} most below Q\ensuremath{\sb{\mathrm{eff}}}; binomial SD with 40 experiments per training set, 0.034). Heavy-tailed settings: Supplementary Table S14.\strut} \\[3pt]
\toprule
Setting & C & m, \ensuremath{\hat{q}} fixed & m, plug-in & PACT-like, \ensuremath{\hat{q}} fixed & PACT-like, plug-in \\
\midrule
\endfirsthead
\toprule
Setting & C & m, \ensuremath{\hat{q}} fixed & m, plug-in & PACT-like, \ensuremath{\hat{q}} fixed & PACT-like, plug-in \\
\midrule
\endhead
\emph{(a) G4} &  &  &  &  &  \\
Two-split, L = 4, 100 cells & 3 & 0.913 (0.34) & 0.962 (0.40) & 0.940 (0.97) & 0.952 (0.99) \\
Two-split, L = 2, 50 cells & 3 & 0.894 (1.08) & 0.964 (1.45) & 0.948 (1.52) & 0.977 (1.69) \\
One-split, L = 2, 100 cells & 3 & 0.914 (1.09) & 0.948 (1.21) & 0.945 (1.13) & 0.966 (1.18) \\
\emph{(b) G4c} &  &  &  &  &  \\
Two-split, L = 4, 100 cells & 8 & 0.876 & 0.953 & 0.942 & 0.952 \\
Two-split, L = 2, 50 cells & 8 & 0.835 & 0.935 & 0.913 & 0.954 \\
One-split, L = 2, 100 cells & 8 & 0.903 & 0.942 & 0.938 & 0.961 \\
\emph{(c) G4c given T: plug-in, by decile 1 / 5 / 10 of (\ensuremath{\hat{Q}} \ensuremath{-} Q\ensuremath{\sb{\mathrm{eff}}})/Q} &  &  &  &  &  \\
Two-split, L = 4, 100 cells & 8 &  & 0.81 / 0.97 / 0.99 &  & 0.93 / 0.96 / 0.96 \\
Two-split, L = 2, 50 cells & 8 &  & 0.66 / 0.97 / 1.00 &  & 0.82 / 0.97 / 0.99 \\
One-split, L = 2, 100 cells & 8 &  & 0.81 / 0.96 / 0.98 &  & 0.91 / 0.97 / 0.98 \\
\botrule
\end{longtable}
\endgroup

\emph{Given the training data} (G4c, C = 8; Table 4(c)), coverage was low when \ensuremath{\hat{Q}} under-estimated Q\ensuremath{\sb{\mathrm{eff}}} (lowest decile: m 0.66--0.81, PACT-like 0.82--0.93) and near 1 when it over-estimated it, while with the oracle Q it was flat (0.93--0.96). Here the common error was 13--15\% of Q (four lines 0.3\%; fMRI 2.4--3.1\%).

\emph{Robustness of \ensuremath{\hat{V}}\ensuremath{\sb{q}}} (Supplementary Section S4.4). At n\ensuremath{\sb{\mathrm{eff}}} \ensuremath{\approx} 2 \ensuremath{\times} 10\ensuremath{\sp{2}} to 10\ensuremath{\sp{4}}, \ensuremath{\hat{V}}\ensuremath{\sb{q}} was 2--3\% low with every condition met, 8\% low with unequal cell counts across training contexts ((B3) violated), close to unbiased under heavy tails, and 22--45\% too small when the training contexts differ in the \emph{shape} of their noise covariance ((B6) violated; coverage for m 0.927--0.939 against 0.940--0.951 with the exact V\ensuremath{\sb{q}}). With test contexts offset from the training population ((B5) violated) \ensuremath{\hat{D}} recovered about 30\% of the \ensuremath{\Delta} term. Contrasts were unaffected (within 0.003 of the exact V\ensuremath{\sb{q}}). In grid G4c every training set redraws the training truths with the noise, so the coverage ``averaged over T'' of Table 4 also averages over the truths, for which \ensuremath{\hat{D}} is the matching estimate. With the truths fixed and only the noise redrawn (30 truth sets per setting, m, C = 4 and 8; Supplementary Section S4.6), the plug-in interval covered within 0.004 of the interval with the exact conditional V\ensuremath{\sb{q}} in every truth set when the conditions held (0.009 at n\ensuremath{\sb{\mathrm{eff}}} \ensuremath{\approx} 2 \ensuremath{\times} 10\ensuremath{\sp{2}}); with unequal noise shapes at n\ensuremath{\sb{\mathrm{eff}}} \ensuremath{\approx} 2 \ensuremath{\times} 10\ensuremath{\sp{2}} it was 0.011--0.013 lower (0.037 in the worst truth set). Fixed-truth coverage varied between truth sets (0.88--0.95 at n\ensuremath{\sb{\mathrm{eff}}} \ensuremath{\approx} 10\ensuremath{\sp{4}}, C = 4) for every interval, the oracle-Q one included.

\emph{Selection by a stability rule.} Where 28--72\% of contexts were flagged by \ensuremath{\hat{q}}\ensuremath{\sb{c}}, dropping them shifted the estimand by +0.07 to +0.48 for the PACT-like predictor and covered E\ensuremath{\sb{c}}R*\ensuremath{\sb{c}} only 0.37--0.92, whereas keeping every context the same interval covered 0.927--0.961 (Supplementary Table S17). At C = 8, experiments with g\ensuremath{\sb{F}} \ensuremath{\geq} 0.25 had about twice the error of the others at low signal (Supplementary Section S4.8).

\subsection{Leave-One-Context-Out}

\emph{The usual interval and why it fails.} In grid G5 the leave-one-out plug-in matched the realised cross-fold covariance of the \ensuremath{\hat{Q}} errors in the three base settings (needed/supplied 0.89--1.01); elsewhere it over-supplied (Supplementary Table S19). The usual interval covered \ensuremath{\theta}\ensuremath{\sb{\mathrm{LOO}}} 0.90--0.97 for single predictors with four contexts, but 0.86--0.87 for contrasts against pre-specified CV per gene and 0.90--0.91 against EB. At C = 4 the standard error of the contrast with CV per gene is short by a factor of only 1.19, but its pivot behaves as if it had about 1.7 degrees of freedom (Supplementary Section S4.16), which equal correlation between folds could not do (Proposition S1). For the contrast with a selected comparator the covariance between fold errors was 40\%, 21\% and 14\% of the needed variance C\ensuremath{\cdot}Var(\ensuremath{\bar{e}}) at C = 4, 7 and 10 (Supplementary Table S28: a measurement of its size, not a test of Proposition 5).

\emph{The nested interval and five alternatives} (Table 5). For the pre-specified comparators the nested interval covered \ensuremath{\theta}\ensuremath{\sb{\mathrm{LOO}}} 0.934--0.968 with four to ten contexts, where the usual interval covered 0.866--0.909. The Nadeau--Bengio interval covered 0.927--0.969: lower than the nested interval at C = 4 for CV per gene (0.927 against 0.960) and higher for EB per gene (0.965 against 0.934), within 0.004 of it at C = 7 and higher at C = 10, at a width of 1.45--1.53 times the usual one against 1.19--1.52 for the nested interval with CV per gene (Table 5) and 1.09--1.26 with EB per gene (Supplementary Table S31). With exchangeable contexts the nested interval was narrower than Nadeau--Bengio from seven contexts (1.34 against 1.47 times the usual width at C = 7, 1.19 against 1.45 at C = 10). It excluded zero more often at C = 7 (0.94 against 0.88), where the rule does not yet allow a decision; at C = 10 all intervals did so in at least 0.98 of data sets. With contexts from a few studies (Table 6; in-study target, not fold-matched) the pair term is 2 to 25 times s\ensuremath{\sp{2}}(\ensuremath{\tilde{X}}). At C = 4 Nadeau--Bengio covered the contrast with CV per gene 0.47 and 0.87 where the nested interval, 3 to 9 times the usual width, covered 1.00 and 0.97; at C = 7 and 10 Nadeau--Bengio covered 0.89--0.98 and the nested interval was the wider of the two (1.8 and 3.5 times the usual width at C = 7, against 1.47).

\emph{Six intervals over 43 settings} (Supplementary Table S30). Beside these three we scored the jackknife and two variants of the nested interval in the six exchangeable and ten clustered pre-specified settings, six of an exact null and 21 of the model with known components, where the pairwise assumptions hold by construction. The mean distance of the coverage from 0.95 was, for the nested interval, 0.010, 0.040, 0.021 and 0.012 in these four groups (0.020 overall), and for Nadeau--Bengio 0.016, 0.099, 0.042 and 0.027 (0.045); the (L \ensuremath{-} 1)\ensuremath{\cdot}\ensuremath{\hat{\gamma}} weight was slightly closer (0.017 overall) and was under 0.93 in two settings at C = 4. The degrees-of-freedom-corrected version (MS\ensuremath{\sb{\mathrm{sym}}} \ensuremath{-} MS\ensuremath{\sb{\mathrm{anti}}} in place of \ensuremath{\hat{\gamma}}) over-covered in 12 of the 15 settings at C = 4, at 1.1--1.7 times the width of the nested interval, as the bias formula (Section 6.3; Supplementary Section S9.4) predicts. The jackknife covered the procedure-level target U at 0.932, 0.954 and 0.950, and no narrower interval did.

\emph{Selection, failures and the size of the pair term.} For a comparator chosen as best of four on the same folds, outside Propositions 5--6, the nested interval covered 0.938, 0.962 and 0.955, an empirical property of the whole selection procedure. The interval under-covered for the procedure comparing \ensuremath{\lambda}\ensuremath{\cdot}m with a comparator selected on the same folds (0.947, 0.876 and 0.892). This failure may reflect both the non-pairwise dependence of the predictor on the training data and comparator selection; the experiment does not separate these effects. The ratio L\ensuremath{\cdot}\ensuremath{\hat{\gamma}}/s\ensuremath{\sp{2}}(\ensuremath{\tilde{X}}) did not separate good from bad cases, so we report it only as a description (Supplementary Section S4.19). Nested cross-validation, adapted to these refits, covered 0.805--0.946 for the selected contrast (Supplementary Section S4.15).

\begingroup\small\setlength{\tabcolsep}{3.0pt}
\renewcommand{\arraystretch}{1.0}
\setlength{\LTpre}{8pt}\setlength{\LTpost}{6pt}
\begin{longtable}{@{}>{\raggedright\arraybackslash}p{136.2pt}>{\raggedright\arraybackslash}p{93.3pt}>{\raggedright\arraybackslash}p{93.3pt}>{\raggedright\arraybackslash}p{93.3pt}@{}}
\multicolumn{4}{@{}p{434.0pt}@{}}{\small\textbf{Table~5.}~Leave-one-context-out intervals, nominal 95\%, item-specific part, LOO plug-in q-term: coverage of \ensuremath{\theta}\ensuremath{\sb{\mathrm{LOO}}} with exchangeable contexts (grid G6, 2,000 experiments, 100 cells; Monte Carlo SE 0.004--0.006 near 0.95, 0.008 near 0.85): usual / Nadeau--Bengio (NB) / nested. ``Selected'': best of the four rules on the same folds (descriptive, outside Propositions 5--6); *: pre-specified. Last row: median half-width relative to the usual interval.\strut} \\[3pt]
\toprule
Quantity & C = 4 & C = 7 & C = 10 \\
\midrule
\endfirsthead
\toprule
Quantity & C = 4 & C = 7 & C = 10 \\
\midrule
\endhead
PACT-like \ensuremath{-} CV per gene* & 0.866 / 0.927 / 0.960 & 0.891 / 0.965 / 0.968 & 0.895 / 0.969 / 0.952 \\
PACT-like \ensuremath{-} EB per gene* & 0.909 / 0.965 / 0.934 & 0.896 / 0.959 / 0.963 & 0.897 / 0.966 / 0.950 \\
PACT-like, R\ensuremath{\sp{\circ}}* & 0.949 / 0.980 / 0.973 & 0.919 / 0.973 / 0.966 & 0.909 / 0.972 / 0.952 \\
m, R\ensuremath{\sp{\circ}}* & 0.923 / 0.965 / 0.987 & 0.940 / 0.983 / 0.968 & 0.943 / 0.984 / 0.955 \\
PACT-like \ensuremath{-} selected & 0.854 / 0.924 / 0.938 & 0.908 / 0.965 / 0.962 & 0.907 / 0.974 / 0.955 \\
\ensuremath{\lambda}\ensuremath{\cdot}m \ensuremath{-} selected & 0.836 / 0.902 / 0.947 & 0.836 / 0.897 / 0.876 & 0.869 / 0.926 / 0.892 \\
Width, CV per gene: NB / nested & 1.53 / 1.52 & 1.47 / 1.34 & 1.45 / 1.19 \\
\botrule
\end{longtable}
\endgroup

\subsection{Study-Clustered Contexts, Genome Scale and an fMRI-Like Setting}

\emph{Clustered contexts} (grid G7; Table 6). The study effect was set so that the median L\ensuremath{\cdot}\ensuremath{\hat{\gamma}}/s\ensuremath{\sp{2}}(\ensuremath{\tilde{X}}) of the pre-specified contrast was about 2 or about 15. The leave-one-out mean was unbiased for U and biased as described in Section 3.5: downwards for a new context from an observed study, upwards by 0.19 to 0.59 for contrasts of the PACT-like panel predictor with a CV-based comparator, for one from a new study (Table 6 shows 0.21 to 0.59; the 0.19 is in Supplementary Table S37). Against the observed-study target, which is not fold-matched (so these are not coverages of the folds' own target), the nested interval covered 0.97--1.00 for the pre-specified contrast (PACT-like \ensuremath{-} CV per gene, Table 6) and 0.92--1.00 over the PACT-like contrasts including that with EB per gene (0.92 at C = 4 with the moderate effect, not shown; usual interval 0.29--0.88 for the pre-specified contrast), at about three (moderate effect) or nine (strong) times the usual width at C = 4 (uninformative with the strong effect: median half-width 1.1 on the skill scale). It under-covered for \ensuremath{\lambda}\ensuremath{\cdot}m \ensuremath{-} selected at C = 7 and 10 (0.82--0.86) and for the PACT-like R\ensuremath{\sp{\circ}}* at C = 4 with the strong effect (0.85). Against the new-study target the nested interval for the PACT-like contrasts did not cover: at C = 4 it covered only through its width (and the contrast with EB per gene, not shown, only 0.77 and 0.11), 0.58--0.60 and 0.00 at C = 7, and 0.005--0.010 at C = 10. For \ensuremath{\lambda}\ensuremath{\cdot}m \ensuremath{-} selected, whose bias against that target was near zero (0.00 to \ensuremath{-}0.03), it covered 0.91--1.00 (Table 6). A fold-matched in-study target would remove much of the in-study bias; it was not computed, and leave-one-study-out was not simulated (Supplementary Section S4.17). One model of study structure only was used.

\begingroup\small\setlength{\tabcolsep}{3.0pt}
\renewcommand{\arraystretch}{1.0}
\setlength{\LTpre}{8pt}\setlength{\LTpost}{6pt}
\begin{longtable}{@{}>{\raggedright\arraybackslash}p{76.1pt}>{\raggedright\arraybackslash}p{63.9pt}>{\raggedright\arraybackslash}p{59.9pt}>{\raggedright\arraybackslash}p{116.8pt}>{\raggedright\arraybackslash}p{43.6pt}>{\raggedright\arraybackslash}p{43.6pt}@{}}
\multicolumn{6}{@{}p{434.0pt}@{}}{\small\textbf{Table~6.}~Leave-one-out coverage with study-clustered contexts (grid G7; nominal 0.95; item-specific part; selected comparator chosen on the same folds; 1,000 experiments at C = 4, 800 at C = 7 and 600 at C = 10, Monte Carlo SE 0.008--0.010 near 0.93). In-study: \ensuremath{\theta}\ensuremath{\sb{\mathrm{LOO}}} for a new context from an observed study, a target that is not fold-matched (Supplementary Section S4.17); new-study: from a new study. Ratio: median L\ensuremath{\cdot}\ensuremath{\hat{\gamma}}/s\ensuremath{\sp{2}}(\ensuremath{\tilde{X}}). Width: median half-width of the nested interval, absolute and relative to the median half-width of the usual one.\strut} \\[3pt]
\toprule
Setting (ratio) & Contrast & Bias of \ensuremath{\bar{X}}: new / in-study & In-study (not fold-matched): usual / NB / nested & Nested, new-study & Width (\ensuremath{\times} usual) \\
\midrule
\endfirsthead
\toprule
Setting (ratio) & Contrast & Bias of \ensuremath{\bar{X}}: new / in-study & In-study (not fold-matched): usual / NB / nested & Nested, new-study & Width (\ensuremath{\times} usual) \\
\midrule
\endhead
C = 4, moderate (2.8) & PACT-like \ensuremath{-} CV per gene & +0.25 / \ensuremath{-}0.05 & 0.76 / 0.87 / 0.97 & 1.00 & 0.62 (3.3) \\
 & \ensuremath{\lambda}\ensuremath{\cdot}m \ensuremath{-} selected & 0.00 / \ensuremath{-}0.07 & 0.57 / 0.69 / 0.96 & 1.00 & 0.34 (3.6) \\
C = 4, strong (25) & PACT-like \ensuremath{-} CV per gene & +0.55 / \ensuremath{-}0.22 & 0.29 / 0.47 / 1.00 & 1.00 & 1.11 (9.2) \\
 & \ensuremath{\lambda}\ensuremath{\cdot}m \ensuremath{-} selected & \ensuremath{-}0.03 / \ensuremath{-}0.26 & 0.00 / 0.00 / 0.93 & 1.00 & 0.47 (18) \\
C = 7, moderate (1.7) & PACT-like \ensuremath{-} CV per gene & +0.21 / \ensuremath{-}0.02 & 0.83 / 0.93 / 0.98 & 0.58 & 0.22 (1.8) \\
 & \ensuremath{\lambda}\ensuremath{\cdot}m \ensuremath{-} selected & 0.00 / \ensuremath{-}0.02 & 0.75 / 0.83 / 0.82 & 0.94 & 0.08 (1.3) \\
C = 7, strong (11) & PACT-like \ensuremath{-} CV per gene & +0.59 / \ensuremath{-}0.06 & 0.75 / 0.93 / 1.00 & 0.00 & 0.36 (3.5) \\
 & \ensuremath{\lambda}\ensuremath{\cdot}m \ensuremath{-} selected & \ensuremath{-}0.01 / \ensuremath{-}0.04 & 0.46 / 0.61 / 0.86 & 0.97 & 0.08 (2.3) \\
C = 10, 4 + 3 + 3 & PACT-like \ensuremath{-} CV per gene & +0.26 / \ensuremath{-}0.01 & 0.88 / 0.97 / 0.99 & 0.005 & 0.13 (1.6) \\
 & \ensuremath{\lambda}\ensuremath{\cdot}m \ensuremath{-} selected & 0.00 / \ensuremath{-}0.01 & 0.80 / 0.87 / 0.84 & 0.91 & 0.05 (1.2) \\
\botrule
\end{longtable}
\endgroup

\emph{Genome scale and an fMRI-like setting} (grid G8). At n\ensuremath{\sb{\mathrm{eff}}} = 4 \ensuremath{\times} 10\ensuremath{\sp{4}} and 10\ensuremath{\sp{5}} the q-term carried at most 0.1\% of the variance, the usual interval under-covered contrasts (0.82--0.90), the nested interval covered 0.92--0.96 and Nadeau--Bengio 0.89--0.93. In the fMRI-like setting (C = 8) the q-term carried 19\% of the variance for m and under 1\% for contrasts, and the nested interval covered 0.95--0.98.

\emph{The shared-replicate failure.} When a replicate component (0.3 times the per-entry noise variance of m\ensuremath{\sp{A}}) is shared by every training context's half A and by side 1, the PACT-like \ensuremath{\hat{R}}\ensuremath{\sp{\circ}}* was biased upward by +0.09 to +0.11 (true value 0.045), through \ensuremath{\hat{R}}, not \ensuremath{\hat{q}}. The remedy is design: training halves and sides as cell halves within one replicate.

\section{Application 1: Perturbation Screens}

For the two Perturb-seq collections (Sections 8.1--8.5), every R* was computed after the data had been analysed for other purposes, and the comparator was chosen after the data were seen; for Emerald Bay (Section 8.6) the plan was written first. The section is exploratory: it shows what the correction and reporting principle change.

\subsection{Data, Design and Predictors}

The four lines come from TxPert's cross-cell-line Perturb-seq release \citep{wenkel2026txpert} of K562 and RPE1 \citep{replogle2022genomescale} and HepG2 and Jurkat \citep{nadig2025trade}: log1p of library-size-normalised counts on 3,352 genes; a response is the mean over a perturbation's cells minus the batch-matched control mean. Sides and training halves are random halves of each perturbation's cells (median 28--59 cells per half), with control cells split too, so the halves share no cell; r\ensuremath{\sb{0}} = 0.006. A line is scored on its 587--606 reliably measured perturbations, with target-gene entries masked; each line is held out in turn (L = 3, C = 4), with J = 20 panels of k = 20 (k = 5 secondary). Over 20 further cell splits the SD of every headline number was 0.0005--0.003 (Supplementary Section S5.7).

\emph{Predictors.} m; \ensuremath{\lambda}\ensuremath{\cdot}m, with the panel's least-squares factor shrunk towards 1 (prior weight 2) and clipped to {[}0.1, 2{]}; the shift-only estimator; and PACT, a panel predictor developed by the author, used as a fixed illustration, not evaluated (Supplementary Section S5.1). PACT uses measurements from side 1, whereas the training-only comparators do not. The observed contrasts quantify PACT's advantage over these specified procedures. They do not isolate the incremental value of side-1 measurements; that would require a matched PACT ablation without those measurements. PACT's control mean for the held-out line comes from side 1 only, but one input, a per-cell sequencing-depth model (a library-size distribution and one dispersion per line) fitted on 2,000 control cells sampled from both sides, reads side-2 control cells, though no scored cell: a formal exception to (A1). Its effect was not measured; a build that took the whole control mean from side 2, sharing twice as much control noise with the truth, scored 0.0001--0.0002 lower than side 1 (Supplementary Section S5.1). In Emerald Bay no input reads side 2. PACT was chosen among nine candidate rules on development data that include these four lines, so its scores here are optimistic \citep{cawley2010overfitting}; the per-gene CV comparator was chosen as the best of the four rules after the data were seen, so no comparator here satisfies condition (F). We make no confirmatory claim. The nested intervals use 12 refits on two training lines each; the q-term moves no interval end by more than 0.0001.

\subsection{What the Correction Changes}

\begingroup\small\setlength{\tabcolsep}{3.0pt}
\renewcommand{\arraystretch}{1.0}
\setlength{\LTpre}{8pt}\setlength{\LTpost}{6pt}
\begin{longtable}{@{}>{\raggedright\arraybackslash}p{59.7pt}>{\raggedright\arraybackslash}p{55.7pt}>{\raggedright\arraybackslash}p{31.4pt}>{\raggedright\arraybackslash}p{96.2pt}>{\raggedright\arraybackslash}p{63.8pt}>{\raggedright\arraybackslash}p{63.8pt}>{\raggedright\arraybackslash}p{27.3pt}@{}}
\multicolumn{7}{@{}p{434.0pt}@{}}{\small\textbf{Table~7.}~Main results of both applications, item-specific part: mean over held-out contexts of R\ensuremath{\sp{\circ}} and R\ensuremath{\sp{\circ}}* with the 95\% context t-interval with the leave-one-out plug-in q-term (usual), and for contrasts the Nadeau--Bengio (NB) and nested intervals (Section 6.3) where refits exist (\textdagger{}: Emerald Bay, the one-panel analysis that Algorithm 1 covers, whose usual and Nadeau--Bengio intervals for PACT \ensuremath{-} CVg are {[}0.154, 0.232{]} and {[}0.137, 0.248{]}; centred on its own means, 0.158 for PACT and 0.193 for the contrast; Section 8.6); number of contexts with R\ensuremath{\sp{\circ}}* \textgreater{} 0. With fewer than eight contexts every interval is descriptive (Section 6.4). Contexts C: four lines 4, Liu 7, Emerald Bay 43, fMRI 8 (pilot 4). CVg, EBg: CV and EB per gene; CVS: CV-shrinkage; affine, ridge: the panel maps of Section 9.1. Pre-specified comparators: CV per gene in Emerald Bay, CVS in the fMRI analyses. Eight-subject fMRI rows: mean over 20 random half draws in parentheses (the primary draw was pre-specified). n/a: not applicable, not saved, or no refits. Full tables: Supplementary Sections S5.8--S5.9, S7 and S8.\strut} \\[3pt]
\toprule
Data, k & Predictor or contrast & R\ensuremath{\sp{\circ}} & R\ensuremath{\sp{\circ}}* {[}usual{]} & NB & Nested & \textgreater{} 0 \\
\midrule
\endfirsthead
\toprule
Data, k & Predictor or contrast & R\ensuremath{\sp{\circ}} & R\ensuremath{\sp{\circ}}* {[}usual{]} & NB & Nested & \textgreater{} 0 \\
\midrule
\endhead
Four lines, 20 & m & 0 & \ensuremath{-}0.141 {[}\ensuremath{-}0.212, \ensuremath{-}0.070{]} & n/a & n/a & 0/4 \\
 & \ensuremath{\lambda}\ensuremath{\cdot}m & 0.110 & \ensuremath{-}0.012 {[}\ensuremath{-}0.192, 0.168{]} & n/a & n/a & 2/4 \\
 & CVg & 0.143 & 0.025 {[}\ensuremath{-}0.135, 0.185{]} & n/a & {[}\ensuremath{-}0.221, 0.271{]} & 2/4 \\
 & PACT & 0.228 & 0.122 {[}\ensuremath{-}0.006, 0.251{]} & n/a & {[}\ensuremath{-}0.066, 0.311{]} & 4/4 \\
 & PACT \ensuremath{-} CVg & 0.086 & 0.097 {[}0.055, 0.140{]} & {[}0.032, 0.163{]} & {[}0.025, 0.170{]} & 4/4 \\
 & PACT \ensuremath{-} EBg & 0.143 & 0.165 {[}0.042, 0.288{]} & {[}\ensuremath{-}0.022, 0.352{]} & {[}0.013, 0.317{]} & 4/4 \\
Four lines, 5 & PACT \ensuremath{-} CVg & 0.020 & 0.022 {[}\ensuremath{-}0.006, 0.051{]} & {[}\ensuremath{-}0.021, 0.066{]} & {[}\ensuremath{-}0.062, 0.107{]} & 4/4 \\
Liu, 20 & PACT & 0.249 & 0.120 {[}\ensuremath{-}0.173, 0.413{]} & n/a & {[}\ensuremath{-}0.162, 0.403{]} & 3/7 \\
 & PACT \ensuremath{-} CVg & 0.099 & 0.123 {[}\ensuremath{-}0.092, 0.338{]} & {[}\ensuremath{-}0.193, 0.439{]} & {[}\ensuremath{-}0.086, 0.332{]} & 5/7 \\
 & PACT \ensuremath{-} EBg & n/a & 0.133 {[}\ensuremath{-}0.101, 0.367{]} & {[}\ensuremath{-}0.211, 0.478{]} & {[}\ensuremath{-}0.089, 0.355{]} & 4/7 \\
Emerald, 20 & m & 0 & \ensuremath{-}0.038 {[}\ensuremath{-}0.042, \ensuremath{-}0.034{]} & n/a & n/a & 0/43 \\
 & PACT & 0.193 & 0.162 {[}0.132, 0.192{]} & n/a & {[}0.118, 0.197{]}\textdagger{} & 41/43 \\
 & PACT \ensuremath{-} CVg & 0.190 & 0.197 {[}0.167, 0.227{]} & {[}0.154, 0.239{]} & {[}0.154, 0.232{]}\textdagger{} & 42/43 \\
 & PACT \ensuremath{-} EBg & 0.191 & 0.198 {[}0.168, 0.227{]} & {[}0.156, 0.239{]} & n/a & 42/43 \\
Emerald, 5 & PACT \ensuremath{-} CVg & 0.047 & 0.049 {[}0.020, 0.078{]} & {[}0.007, 0.091{]} & n/a & 31/43 \\
fMRI pilot, 100 & m & 0 & \ensuremath{-}1.163 {[}\ensuremath{-}1.546, \ensuremath{-}0.781{]} & n/a & n/a & 0/4 \\
 & affine \ensuremath{-} CVS & 0.055 & 0.118 {[}0.046, 0.190{]} & {[}0.008, 0.228{]} & n/a & 4/4 \\
fMRI, 100 & m & 0 & \ensuremath{-}0.872 (\ensuremath{-}1.013) {[}\ensuremath{-}1.342, \ensuremath{-}0.401{]} & n/a & {[}\ensuremath{-}1.370, \ensuremath{-}0.373{]} & 0/8 \\
 & CVS & 0.164 & \ensuremath{-}0.536 (\ensuremath{-}0.669) {[}\ensuremath{-}0.885, \ensuremath{-}0.187{]} & n/a & {[}\ensuremath{-}0.890, \ensuremath{-}0.182{]} & 0/8 \\
 & panel affine & 0.229 & \ensuremath{-}0.425 (\ensuremath{-}0.534) {[}\ensuremath{-}0.799, \ensuremath{-}0.050{]} & n/a & {[}\ensuremath{-}0.805, \ensuremath{-}0.044{]} & 1/8 \\
 & affine \ensuremath{-} CVS & 0.065 & 0.112 (0.135) {[}0.021, 0.203{]} & {[}\ensuremath{-}0.022, 0.245{]} & {[}0.017, 0.206{]} & 7/8 \\
fMRI, 200 & affine \ensuremath{-} CVS & 0.100 & 0.182 {[}0.098, 0.267{]} & {[}0.059, 0.306{]} & {[}0.092, 0.273{]} & 8/8 \\
 & ridge \ensuremath{-} CVS & 0.089 & 0.155 {[}0.077, 0.233{]} & {[}0.041, 0.269{]} & {[}0.067, 0.244{]} & 8/8 \\
fMRI, 50 & ridge \ensuremath{-} CVS & \ensuremath{-}0.181 & \ensuremath{-}0.387 {[}\ensuremath{-}0.694, \ensuremath{-}0.080{]} & {[}\ensuremath{-}0.836, 0.063{]} & {[}\ensuremath{-}0.706, \ensuremath{-}0.068{]} & 0/8 \\
\botrule
\end{longtable}
\endgroup

The reference noise is 12\% of the item-specific deviation (\ensuremath{\hat{q}}\ensuremath{\sp{\circ}} = 0.123 {[}0.069, 0.176{]}). Against the noise-free reference PACT's item-specific skill falls from R\ensuremath{\sp{\circ}} = 0.23 to R\ensuremath{\sp{\circ}}* = 0.12, positive in all four lines, and \ensuremath{\lambda}\ensuremath{\cdot}m's from 0.11 to \ensuremath{-}0.01: \ensuremath{\lambda}\ensuremath{\cdot}m's R\ensuremath{\sp{\circ}} (0.110) is below \ensuremath{\hat{q}}\ensuremath{\sp{\circ}} (0.123), the estimated score of m* itself against m (Section 3.3; Table 7; Supplementary Fig. S2). As a ratio of means PACT's R\ensuremath{\sp{\circ}}* is 0.111 {[}Fieller 0.017, 0.290{]} (Supplementary Section S5.2), a description: under leave-one-out this set carries no pair term.

\subsection{Contrasts With Training-Only Comparators}

All four training-only rules earn positive skill over the measured m (R\ensuremath{\sp{\circ}} 0.07--0.14). Against m* the EB and SURE rules stay below zero, while the cross-validated rules shrink more (factor about 0.55, against 0.88 for SURE) and are indistinguishable from m*. The per-gene CV rule had the highest mean R\ensuremath{\sp{\circ}}* and is the comparator; the two richer rules (R\ensuremath{\sp{\circ}}* \ensuremath{-}0.095 and \ensuremath{-}0.069) were below it (Supplementary Section S5.4).

\emph{The decision contrast.} PACT exceeded the per-gene CV rule by 0.097 on the R\ensuremath{\sp{\circ}}* scale, 0.086 on the q-free R\ensuremath{\sp{\circ}} scale and 8.1 \ensuremath{\times} 10\ensuremath{\sp{3}} in energy units, positive in every line (0.068--0.128). The usual interval {[}0.055, 0.140{]} under-covers at C = 4; the nested interval was {[}0.025, 0.170{]} and the Nadeau--Bengio interval {[}0.032, 0.163{]}. The two alternative nested versions give {[}0.034, 0.161{]} ((L \ensuremath{-} 1)\ensuremath{\cdot}\ensuremath{\hat{\gamma}}) and {[}\ensuremath{-}0.014, 0.209{]} (MS\ensuremath{\sb{\mathrm{sym}}} \ensuremath{-} MS\ensuremath{\sb{\mathrm{anti}}} in place of \ensuremath{\hat{\gamma}}). With four lines the pair term rests on two effective degrees of freedom, so whether an interval excludes zero depends on how that term is estimated; the contrast is descriptive. Against EB per gene and SURE global the contrast was 0.165 and 0.178 (nested {[}0.013, 0.317{]} and {[}0.043, 0.313{]}); against CV global it was 0.118, with a pair-term ratio of 15.8 and nested interval {[}0.015, 0.221{]}. On the energy scale the pair-term ratio for PACT \ensuremath{-} EB per gene and PACT \ensuremath{-} SURE global was 15--25 against 0.75--0.83 on the R\ensuremath{\sp{\circ}}* scale (Section 6.3, \emph{Scale}), and their nested energy intervals include zero.

\emph{Scope of the interval.} In the model of study structure matched to this design (two studies \ensuremath{\times} two contexts), the leave-one-out mean exceeded the new-study target by +0.25 on the skill scale for PACT-like \ensuremath{-} CV per gene (a simulated bias, not scaled to the observed contrast), and on the four screens shared with the Liu collection the same contrast was \ensuremath{-}0.038 (Section 8.5). The nested interval is an exploratory, model-based uncertainty display, not a calibrated confidence interval for further lines from these two studies or for new studies; PACT was developed on these lines, the cross-validated factors fall from about 0.56 to 0.37--0.48 in the two-line refits, so (H2) holds only approximately, and with C = 4 an exact sign test reaches only p = 1/16.

\emph{Panel size and \ensuremath{\lambda}\ensuremath{\cdot}m.} With k = 5 the contrast fell to 0.022, positive in every line, with every interval including zero (nested {[}\ensuremath{-}0.062, 0.107{]}). \ensuremath{\lambda}\ensuremath{\cdot}m did not exceed the comparator (\ensuremath{-}0.037, nested {[}\ensuremath{-}0.100, 0.026{]}, negative in all four lines), so its apparent item-specific skill is attainable without the panel.

\subsection{A Consistency Check: Downsampling the Reference}

For a fixed prediction \ensuremath{\hat{R}}* should not depend on how many cells built the reference, whereas R should. Keeping a random 50\%, 25\% or 12.5\% of the perturbed cells in each half of each training line (three draws each), the cross-split \ensuremath{\hat{Q}}\ensuremath{\sp{\circ}} grew 2.00-, 4.00- and 7.99-fold, as 1/(cells) predicts, and \ensuremath{\hat{q}}\ensuremath{\sp{\circ}} rose from 0.12 to 0.52. With predictions fixed, R\ensuremath{\sp{\circ}} rose by 0.35--0.45 for every predictor (PACT 0.23 \ensuremath{\rightarrow} 0.58), while R\ensuremath{\sp{\circ}}* moved by at most 0.008 (PACT 0.122 \ensuremath{\rightarrow} 0.117; Supplementary Section S5.5). This checks the implementation under real data structure, not the noise model.

\subsection{Sensitivity to Benchmark Construction: The Liu Collection}

The Liu collection \citep{liu2026structured, liu2026hkudata} re-processes the same four screens with three others and builds a different benchmark: seven held-out contexts with their own cell halves, a reference averaging, per perturbation, the 7--8 training contexts in which it is measured (with \ensuremath{\hat{Q}}\ensuremath{\sb{\ensuremath{-}}}\ensuremath{\sp{+}}), a larger perturbation pool, and panels drawn from perturbations measured everywhere: a sensitivity analysis, not a replication. The decision contrast did not hold (Table 7): PACT \ensuremath{-} CV per gene was 0.123, nested {[}\ensuremath{-}0.086, 0.332{]}. On the four shared screens its mean was \ensuremath{-}0.038; the positive mean came from the three new contexts. R* is a property of the data, the training set and the item pool, not of the predictor alone (Supplementary Section S5.6).

\subsection{A Third Collection With Many Contexts: Emerald Bay}

The Emerald Bay drug screen \citep{tahoebio2025emeraldbay} pools cancer cell lines in the same wells. Of the 52 lines on its dataset card we analyse the 43 with at least 50 of the 91 drug conditions at 100 cells or more, chosen from metadata only; items are the 91 conditions, features 2,000 genes (C = 43). The plan, written before any skill score was computed, fixed the halves, \ensuremath{\hat{Q}}\ensuremath{\sb{\ensuremath{\times}}}, J = 20 panels of k = 20, the predictors, the per-gene CV rule as the primary comparator, and the intervals. The analysis is exploratory: the data had been seen once before, PACT ran without its negative-binomial step, and PACT's development data share 14 of the screen's 27 drugs.

Here \ensuremath{\hat{q}}\ensuremath{\sp{\circ}} = 0.037. The 1,806 refits re-scored only each fold's first panel, so the nested interval that Algorithm 1 covers is that of the one-panel analysis: 0.193 {[}0.154, 0.232{]}, 1.01 times that analysis's usual width (Nadeau--Bengio {[}0.137, 0.248{]}; pair-term ratio 0.01). Under the rule of Section 6.4 the pre-specified contrast is resolved in favour of PACT for lines like these 43 in one pooled experiment, for the one-panel analysis that Algorithm 1 covers; we regard the analysis as exploratory for the reasons above. Over all 20 panels, the pre-specified decision contrast was 0.197 {[}0.167, 0.227{]} (usual interval), positive in 42 of 43 lines. A hybrid that combines the fold means of all 20 panels with the influence adjustments I\ensuremath{\sb{c}}/C and \ensuremath{\hat{\gamma}} of the one-panel refits gave {[}0.167, 0.227{]} (the same to three decimals as the 20-panel usual interval, and 1.02 times its width); it is outside Algorithm 1 and is a descriptive hybrid uncertainty interval whose coverage has not been assessed. No nested interval exists for PACT \ensuremath{-} EB per gene (the refits stored only m, the per-gene CV rule and PACT). \ensuremath{\lambda}\ensuremath{\cdot}m did not exceed the comparator. Post hoc, the k = 20 result survived rebuilding PACT's negative-binomial step from side-1 controls (0.229) and dropping the 61 conditions with a shared drug (0.160), whereas the k = 5 gain (0.049) vanished without those conditions (Supplementary Section S8).

\emph{A check of the intervals on real data.} Under a design fixed before any subset was scored, 1,000 random subsets of C = 4 lines and 300 of C = 8 were each analysed alone by leave-one-line-out with all nested refits (one k = 20 panel per line; CV per gene the pre-specified comparator; no q-term, because estimate and target share each fold's \ensuremath{\hat{Q}}). Each subset's intervals were scored against its own fold-conditional target \ensuremath{\theta}\ensuremath{\sb{\mathrm{LOO}}}(S), which is \ensuremath{\theta}\ensuremath{\sb{\mathrm{LOO}}} (Section 3.5) for the subset S of lines. It was estimated by scoring every fold's rules on the 40 or 36 lines outside its training set. These include the fold's held-out line; without it the nested coverage was 0.978 and 0.943. The jackknife was scored against the procedure-level target U (Supplementary Table S74). For the decision contrast the nested interval covered 0.981 at C = 4 and 0.953 at C = 8, at 1.18 and 1.07 times the usual width (Nadeau--Bengio 0.980 at about 1.5 times), and excluded zero in 90\% of the C = 8 subsets against 71\% for Nadeau--Bengio. Its misses were lopsided: the target lay below the interval, the error that matters for a conclusion in favour, in 0.014 and 0.037 of subsets, and above it in 0.005 and 0.010. The pair term is small on these lines (median L\ensuremath{\cdot}\ensuremath{\hat{\gamma}}/s\ensuremath{\sp{2}}(\ensuremath{\tilde{X}}) 0.16 and 0.06), which is why the usual interval did better here (0.944, 0.933) than in simulation: the check shows that the nested interval does no harm and costs little width where the pair term is small, not that it repairs coverage where that term is large. It validates neither coverage of the exact noise-free target, error of \ensuremath{\hat{Q}} included, nor the 43-line hybrid. Further limits: the lines come from one experiment and share wells and controls, so subsets overlap and are not independent draws (a delete-one-line jackknife over the 43 lines gives the nested coverage an SE of 0.009 at C = 4 and 0.05 at C = 8, so the nested and usual intervals are not distinguished there); and no failure criterion was fixed in advance.

\section{Application 2: Functional MRI (Natural Scenes Dataset)}

\subsection{Data and Design}

The Natural Scenes Dataset \citep{allen2022massive} contains 7T fMRI responses of eight subjects to natural images. We z-scored the single-trial estimates of each voxel within its session and averaged the voxels of each of 72 HCP-MMP1 hemisphere-parcels (a standard cortical parcellation); items are images, features parcels and contexts subjects. Two repeats per subject and image were assigned at random to halves A and B. A four-subject pilot (1,000 images; L = 3) was followed by an extension to all eight subjects (766 images; L = 7). The reference is the leave-one-subject-out group mean \citep{nastase2019measuring}, with \ensuremath{\hat{Q}}\ensuremath{\sb{\ensuremath{\times}}}. Predictors: m; CV-shrinkage of m per parcel (the training-only comparator: m rescaled about its parcel mean by a factor chosen by leave-one-training-subject-out cross-validation); and panel affine and ridge maps per parcel (the affine map is side 1's panel mean plus m's deviation from its panel mean times the least-squares slope of side 1 on m over the k panel images; the ridge map regresses side 1 on the training subjects' responses and m over the panel images; k \ensuremath{\in} \{50, 100, 200\}, J = 20; Supplementary Section S7). Each plan was written before any skill quantity was computed.

\emph{Independence.} Halves were drawn without regard to sessions or runs (at k = 100, 94\% of scored side-2 trials share a session with a panel trial), so slow drift or z-scoring constants could enter both halves ((A3), (B1)) and the panel fit ((A1)); randomising repeats to halves does not by itself remove dependence from shared session preprocessing or physiological variation. Two post hoc sensitivity analyses address this without establishing independence (Supplementary Section S7): a session-disjoint redraw and side-1 z-scoring. Panel affine \ensuremath{-} CV-shrinkage was then 0.102 {[}0.043, 0.161{]} and 0.124 {[}0.051, 0.197{]} at k = 100 (primary 0.112), every single-predictor R\ensuremath{\sp{\circ}}* stayed negative, and no unadjusted usual or nested interval changed whether it excluded zero. The Holm-adjusted p-values of Section 9.2 did change for the nested interval: those of affine at k = 100 and ridge at k = 50 fell from 0.097 to 0.029--0.040 in both analyses, and that of ridge at k = 200 rose to 0.049 under side-1 z-scoring. A session component shared by a training subject's halves cancels in m\ensuremath{\sp{A}} \ensuremath{-} m\ensuremath{\sp{B}} and is counted as signal. It therefore understates \ensuremath{\hat{q}} and makes R* too high, so it cannot explain levels below zero. The full-array form of the q-term, which does not assume noise independent across images, moved no interval end by more than 0.013.

\subsection{Results}

\emph{The level.} About half of the item-specific yardstick was reference noise (\ensuremath{\hat{q}}\ensuremath{\sp{\circ}} = 0.47--0.58 per subject in the pilot; 0.44 on average with seven training subjects), against 0.12 in the Perturb-seq lines. Against the measured group mean every predictor other than m itself looked good in the pilot (R\ensuremath{\sp{\circ}} = 0.25--0.37, the training-only CV-shrinkage 0.29), and all but one looked positive with eight subjects (R\ensuremath{\sp{\circ}} up to 0.27; the exception is the panel ridge map with k = 50, R\ensuremath{\sp{\circ}} = \ensuremath{-}0.015). Against the noise-free group mean every predictor was below zero (R\ensuremath{\sp{\circ}}* = \ensuremath{-}0.34 to \ensuremath{-}1.16 (m at k = 100) in the pilot and \ensuremath{-}0.35 to \ensuremath{-}0.93 with eight subjects; Table 7; in the pilot the interval omits a covariance of 11--19\% of SE\ensuremath{\sp{2}} for m, Section 6.2). The claim is about the sign: with \ensuremath{\hat{q}} near one half R* is steep in \ensuremath{\hat{q}}, so magnitudes depend on the half draw (single-predictor SD 0.11--0.16 over 20 draws). None of the predictors examined did better than the noise-free group mean.

\emph{An internal check.} From three training subjects to two, naive R\ensuremath{\sp{\circ}} rose by 0.09--0.13 for every predictor in the pilot while R\ensuremath{\sp{\circ}}* changed by \ensuremath{-}0.05 to +0.05. The Spearman--Brown formula \citep{spearman1910correlation, brown1910some}, which predicts the reliability of an average from the number of units averaged, predicted the reference's \ensuremath{\hat{q}}\ensuremath{\sp{\circ}} at L = 2 from L = 3 within 0.02--0.04 per subject (Supplementary Section S7).

\emph{Contrasts.} Contrasts were 2.1--2.2 times larger on the R* scale in the pilot and 1.7--1.8 times larger with eight subjects (the factor 1/(1 \ensuremath{-} \ensuremath{\hat{q}}), which is 2.15 and 1.77; resolved contrasts at k = 100 and 200), with ranks and per-subject signs unchanged. The plan of the eight-subject extension pre-specified every panel size (k = 50, 100, 200) and both panel maps against CV-shrinkage, with the context t-interval primary and the nested interval secondary; it named no single primary k. These are six claims, which the intersection--union argument of Section 6.4 does not cover, so a Holm adjustment over the six is reported (p-values from the t\ensuremath{\sb{7}} pivot of each interval; Supplementary Table S68). At k = 200 the unadjusted intervals of both maps exclude zero under all three constructions (Table 7): panel affine exceeded CV-shrinkage by 0.182 and ridge, with eight regressors per parcel at L = 7, by 0.155. After a Holm adjustment over the six pre-specified contrasts the nested and usual intervals still exclude zero (adjusted p = 0.012 and 0.022; 0.008 and 0.011) and the Nadeau--Bengio interval does not (0.062 and 0.074). The pivot has not been checked at the adjusted level (the simulations are at the 95\% level), Holm controls the familywise error only if the component p-values are valid, and under side-1 z-scoring the ridge contrast survives the adjustment only marginally (0.049; Section 9.1). We report these as intervals, not verdicts: nominal, exploratory results that are sensitive to the interval procedure, and that rest on a threshold of eight contexts and an adjustment both set after the data were known. The unadjusted nested intervals also exclude zero for affine at k = 100 (0.112) and, on the negative side, for ridge at k = 50 (\ensuremath{-}0.387); neither survives the adjustment in the primary draw (adjusted p = 0.097), and Nadeau--Bengio reaches zero for both. The four-subject pilot (0.118 at k = 100; no refits, C = 4) is descriptive. The nested interval was 1.03--1.13 times the usual width; over 20 half draws contrasts had SD 0.03--0.04 (0.14 for ridge at k = 50), and the k = 200 contrasts stayed below 0.05 after the adjustment in 15 and 12 of the draws.

\emph{The q-term matters here.} The common error of \ensuremath{\hat{Q}} was 2.4\% of \ensuremath{\hat{Q}} in the pilot and 3.1\% with eight subjects (2.3--2.4\%, full-array form). The population is subjects like these eight.

\section{Discussion: Scope and Limits}

\emph{What the correction needs.} Two training halves that differ only by noise, as cell halves of pooled screens or randomised repeats provide. A component shared by the halves is invisible to it; one shared by the reference and the panel side biases \ensuremath{\hat{R}} itself (Section 7.6). The algebra applies to any split-half skill score with a quadratic loss whose baseline averages noisy training data.

\emph{What to report.} (1) The contrast with pre-specified training-only comparators as the decision quantity, on the R* scale with per-context values, with the q-free R-scale contrast and the energy contrast as checks; under leave-one-context-out the usual, Nadeau--Bengio and nested intervals side by side; the decision rule of Section 6.4; claims read as gains over the comparator class, not as the value of the new-context measurements. (2) R and R* for the level, and \ensuremath{\hat{q}}. (3) How m* was constructed: training set, item pool and how the halves were formed. (4) The population of contexts the analysed ones represent. Claims about contexts from new studies need held-out studies: with three or more, leave-one-study-out; with two, no such claim is available. The correction changed the reading of the cell-line levels (\ensuremath{\lambda}\ensuremath{\cdot}m: R\ensuremath{\sp{\circ}} = 0.11 but R\ensuremath{\sp{\circ}}* = \ensuremath{-}0.01) and turned every positive fMRI level negative; with 43 cell lines it lowered levels by only 0.03--0.04.

\emph{Inference.} Proposition 7 says when a q-term is needed and how large it must be, with one shared training set and Gaussian context effects; that the plug-in supplies enough is proved only in a narrow regime. Coverage given the training data varies with the realised error of \ensuremath{\hat{Q}} (Table 4(c)). Under leave-one-context-out the usual interval under-covers for contrasts with few contexts. In simulation, with exchangeable contexts, the nested interval raised coverage to 0.93--0.97 for contrasts of a ridge-type panel predictor with pre-specified training-only rules, from four contexts on, and so did the Nadeau--Bengio correction from seven, with no refits; from seven contexts the nested interval was the narrower (1.2--1.3 against 1.5 times the usual width), and with clustered contexts the wider (Table 6). With four contexts every interval is descriptive. On overlapping subsets of 43 real cell lines, with one panel per line and a small pair term, it covered 0.98 and 0.95 with four and eight lines (SE 0.05; Section 8.6) for a plug-in target that shares its reference-noise estimate, which assesses neither the q-term nor the 43-line hybrid. Its limits: the bias of its pair term can have either sign; its truncation, weight and t reference are outside the theory (Section 6.1); a first-order covariance between fold errors and other folds' q-biases is not estimated (Section 6.2); its simulated coverage is for one simulator family; and it under-covered for \ensuremath{\lambda}\ensuremath{\cdot}m compared with a comparator selected on the same folds, which may reflect the non-pairwise dependence of \ensuremath{\lambda}\ensuremath{\cdot}m on the training data, the selection, or both.

\emph{Design before interval.} A calibrated interval about the wrong target can mislead. With study-clustered contexts the leave-one-out mean estimates skill with a same-study partner in the training set; in simulation it exceeded the new-study target by 0.19 to 0.59 for contrasts of a panel predictor with a CV-based comparator, and none of the intervals studied is justified for that target: a change of target, not a failure of variance estimation. The estimand and the benchmark design matter more than the interval formula. The reversal on the screens shared with the Liu collection is consistent with this bias; that is a hypothesis to test with leave-one-study-out, a design principle whose inferential performance was not simulated.

\emph{Limits of \ensuremath{\hat{V}}\ensuremath{\sb{q}}.} It assumes one noise shape up to scale across training contexts ((B6)) and cannot see an offset of the new contexts' population ((B5)); both matter only at small n\ensuremath{\sb{\mathrm{eff}}}. The leave-one-out plug-in has no theory of its own; in simulation it was 24--50\% too small when the noise shape differed between contexts, costing at most 0.012 in coverage.

\section*{Software and Data}

The code is not released with this preprint. A Python package implementing every estimator and interval, and every analysis script, will be released with a later version under an open-source licence, together with an archived snapshot, the per-panel statistics of the perturbation data sets, the saved PACT predictions, the PACT code with its refits, the simulation code with seeds, a run script that regenerates every table and figure, and the analysis plans and their amendments (author-held documents, not independent registrations). The perturbation data sets are public (Supplementary Table S40; the Emerald Bay revision used is pinned). The Natural Scenes Dataset is available from its authors under a data use agreement; the scripts that process it will be released with the code.

\section*{Conflict of Interest}

The author declares no competing interests. PACT, the panel predictor of Section 8, was developed by the author.

\section*{Funding}

This work received no specific funding.

\section*{Acknowledgements}

Collection of the NSD dataset was supported by NSF IIS-1822683 and NSF IIS-1822929. The author used AI tools for code, analysis and writing, as described in the section Use of AI tools.

\section*{Supplementary Material}

Supplementary material is available online.

\bibliographystyle{abbrvnat}
\bibliography{refs}
\end{document}